\documentclass[letterpaper]{article} 
\usepackage{aaai2027}  
\usepackage[hyphens]{url}  
\usepackage{graphicx} 
\usepackage{natbib}  
\usepackage{caption} 
\usepackage{booktabs}
\graphicspath{{figure/}}
\title{Locate, Then Orient: Factorized Supervision for Situated Pose Retrieval in 3D Scenes}
\author{
    Cheoloh Park, Jongmin Lee
}
\affiliations{
    Department of Computer Science and Engineering\\
    Chung-Ang University, Seoul, Republic of Korea\\
    \leavevmode\pdfstartlink attr{/Border [0 0 0]} user{/Subtype /Link /A << /S /URI /URI (https://spatial.cau.ac.kr/) >>}Spatial Intelligence Lab.\pdfendlink\\
    ppco915@cau.ac.kr, jmlee@cau.ac.kr
}

\begin{document}
\pagestyle{plain}\thispagestyle{plain}

\maketitle

\begin{abstract}
Egocentric descriptions in 3D scenes are meaningful only relative to the position and
orientation of the described agent. Yet situated reasoning systems typically estimate
this situation as an auxiliary byproduct of question answering and supervise a single
pose prediction. This formulation obscures a fundamental dependency: the orientation
implied by a description depends on where the agent stands, and multiple poses may
remain plausible. We introduce VantagePoint, a standalone situated pose retrieval
method that scores candidate positions over a bounded lattice of the scene, with an
orientation density at each. VantagePoint factorizes the pose distribution
into a position marginal and an orientation conditional. The position marginal is
supervised across the scene, whereas the orientation conditional is supervised only
near the annotated standpoint, a separation that a joint target over poses cannot express.
A circular-harmonic compatibility field represents multimodal
orientation distributions, and marginal decoding first retrieves distinct position
candidates before assigning orientation alternatives and reranking the resulting poses.
We evaluate situation estimation by joint accuracy, requiring position and orientation
to be correct simultaneously. In a controlled comparison on SQA3D using the same frozen
scene representation, VantagePoint doubles the tight joint accuracy of a re-implemented
situated reasoning baseline under its published recipe, from $7.8$ to $15.7$, with $9\times$
fewer trainable parameters. Orientation accuracy at $15^{\circ}$ improves by $10.2$ points at
comparable position accuracy. The same formulation transfers to MSQA-ScanNet both zero-shot and after retraining.
\end{abstract}

\begin{links}
    \link{Code}{https://github.com/ppco915/VantagePoint}
\end{links}

\section{Introduction}

Humans understand language spoken from within a scene by perspective-taking, and
embodied agents require the same ability, because embodied language is egocentric.
Expressions such as ``the door on
my left'' or ``the desk behind me'' are indexical, and their interpretation is undetermined
until the position and orientation of the speaker are
fixed~\cite{levinson,comfort}.
Over real indoor reconstructions, SQA3D~\cite{sqa3d} pairs every question with a
\emph{situation description} that places the agent, and understanding is defined as
reasoning from that placement.
Yet despite rapid progress in 3D
vision--language models~\cite{threedllm,threedvista,leo}, the
situation that egocentric language presupposes is usually supplied as an input, or computed
only as an auxiliary byproduct of answering systems (Figure~\ref{fig:teaser}).

\begin{figure}[t]
\vspace{2.43pt}
\centering
\includegraphics[width=0.95\columnwidth]{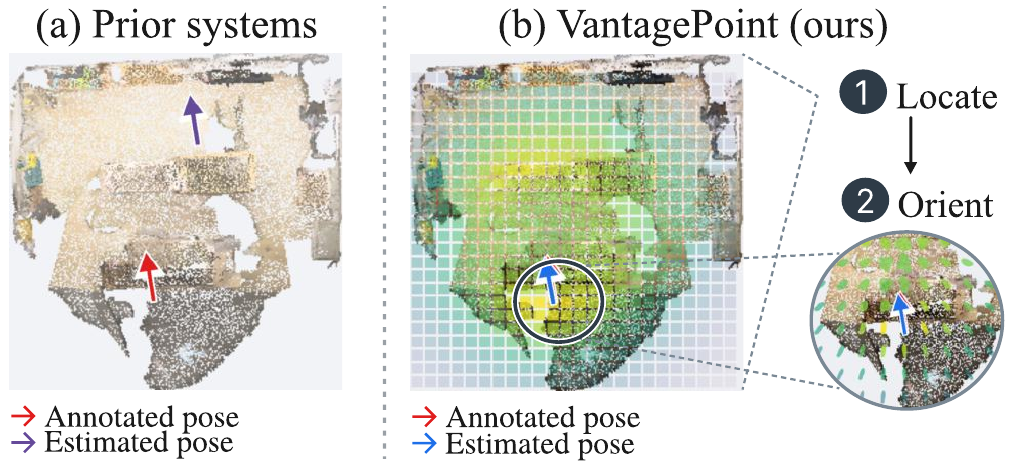}
\setcounter{figure}{0}%
\caption{Situation estimation as a byproduct versus as retrieval. (a) Prior systems commit to a single pose, whose orientation can be correct at the wrong standpoint.
(b) VantagePoint estimates orientation only where position is supported.}
\label{fig:teaser}
\end{figure}

Prior work already establishes that correct estimation matters to situated reasoning.
When a system re-encodes the scene from its estimated situation, its answering inherits the estimation
error~\cite{sig3d}.
A
recent system answers best when its scene representation is centered on the annotated
standpoint~\cite{onecanvas}, and another answers markedly better on the questions
where its own situation estimate is correct~\cite{loc3rvlm}, a correlational comparison. Despite this evidence, situated work mostly treats the situation as an input~\cite{spartun3d,msqa}, or estimates it as an auxiliary component that serves the answering system by design~\cite{sig3d,view2cap}.
Whether regressed or classified over anchors, its estimate is a single committed pose
that cannot represent the alternatives a description leaves open.
Recent work has begun to report the situation as a
primary result~\cite{loc3rvlm}. However, it estimates the situation from 2D video at test time rather than from
a 3D scan.

Language-based localization makes recovering a location the task itself~\cite{scanrefer,way,text2pos,text2loc}.
Yet, apart from concurrent work~\cite{langloc}, it localizes an object or a position, not the orientation
that egocentric language most directly constrains.
Contact and proximity often fix where one
stands, but scene geometry alone rarely determines which way one faces.

The situation is thus established as important but rarely studied as a task of its own. To close this gap we introduce \textbf{VantagePoint}, a situated pose retrieval
method that casts
perspective-taking as retrieval over the standpoints of the scene.
The orientation that a
description implies depends on where the agent stands, so a distant position has no reason to
share the annotated orientation. The supervision is therefore factorized, covering position
everywhere and orientation only where position is correct.
Because the scene is
given, the poses an agent can occupy form a bounded, enumerable lattice over its
extent, so recovering the described situation is selection among candidates rather
than open-world regression.
Among situated systems, SIG3D~\cite{sig3d} recasts the position of the agent as classification over the scene tokens and regresses the orientation, whereas VantagePoint retrieves both.
A dense text-conditioned compatibility field
scores every candidate pose jointly over position and orientation. Orientation is a
first-class output, a distribution over $SO(2)$ rather than a
single estimate, motivated by dense distributional rotation estimation~\cite{implicitpdf}.
VantagePoint adopts
the formulation of language-based localization and extends its output from a position to the full pose.
In short, the model locates, then orients.

Our contributions are as follows:
\begin{itemize}
\item We cast situation estimation as retrieval over an enumerable lattice of standpoints,
the first formulation to output a score for every candidate standpoint of the described agent together with an orientation distribution at each.
\item We introduce a factorized objective on the chain-rule factors of the pose. It contrasts
position over the whole scene and supervises orientation only near the annotated standpoint, a
separation that a joint target over poses cannot express. The objective is not tied to our
architecture. Applied to the estimation stack of a situated reasoning baseline, it also improves
joint accuracy.
\item We evaluate situation estimation by joint accuracy and its exact decomposition into position accuracy and conditional orientation accuracy. On SQA3D, VantagePoint improves orientation and joint accuracy substantially over our re-implementation of that baseline at comparable position accuracy, with $9\times$ fewer trainable parameters. It transfers zero-shot and after retraining to MSQA-ScanNet~\cite{msqa}, where situation estimation has not been reported.
\end{itemize}

\begin{figure*}[t]
\vspace{1.77pt}
\centering
\includegraphics[width=0.97\textwidth]{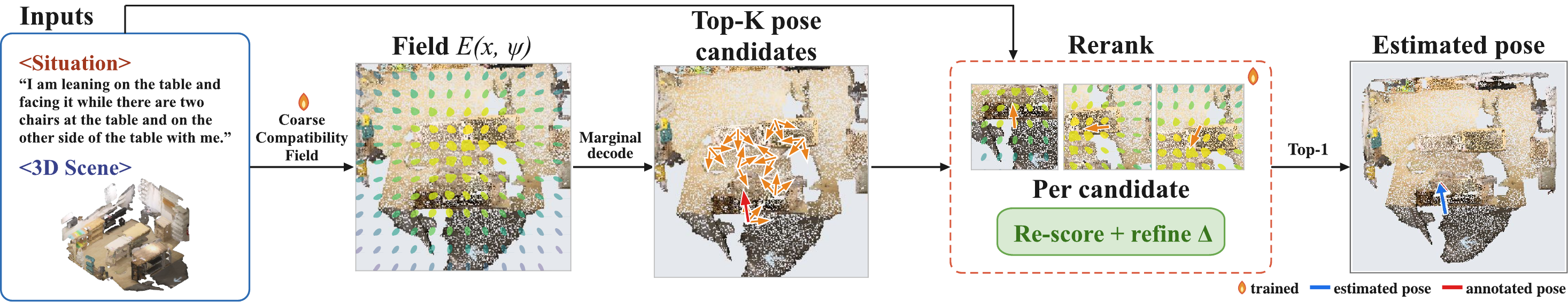}
\setcounter{figure}{1}%
\caption{Overview of VantagePoint.
The compatibility field scores every candidate pose. Marginal decoding proposes the top-$K$ candidates. The reranker verifies and refines the best into the estimated pose.}
\label{fig:pipeline}
\end{figure*}

\section{Related Work}

\subsection{Situated Reasoning in 3D Scenes}
Recent 3D
vision--language models generalize across several tasks of 3D scene understanding, such as object localization,
question answering, and dense captioning~\cite{threedllm,leo,threedvista,llava3d,videothreedllm}.
They are generalist reasoners, and none treats situation estimation as a task in its own right.
In embodied question answering, an agent explores an environment or reasons over
memory of it to answer a query~\cite{embodiedqa,openeqa}. Situated
question answering, introduced by SQA3D~\cite{sqa3d}, instead fixes the agent at a described standpoint on a static scan.
Every question is paired with a situation description,
and the answer must be produced from that perspective.
Subsequent work differs in how it uses the situation.
SIG3D~\cite{sig3d} estimates a situation vector with an anchor-based head and re-encodes
visual tokens from the estimated viewpoint. Spartun3D~\cite{spartun3d} and MSQA~\cite{msqa}
scale situated supervision with generated data while treating the situation purely as an
input, with no estimation metric. \citet{view2cap} derive situated data from scanning
trajectories and add an anchor-based grounding module. Loc3R-VLM~\cite{loc3rvlm}
models the situation explicitly inside a video VLM and foregrounds situation estimation as
a headline result.
EagleVision~\cite{eaglevision} emits poses on a bird's-eye-view map only to request new
views, and no pose is scored against the annotated situation.
VantagePoint shares the situated task~\cite{sqa3d}. It
departs from the answering systems in the role of the situation, which is the task itself rather than a byproduct
of the answering objective, evaluated against the annotated pose.

\subsection{Language-Based Localization}
Language-based localization takes several forms.
In indoor scans, 3D visual grounding localizes or identifies the referred object from
natural-language descriptions~\cite{scanrefer,referit3d}.
In embodied-dialog localization, the
position of an observer is inferred on an indoor map from natural-language
dialog~\cite{way,dialoc}.
City-scale work localizes a described position in outdoor maps. Text2Pos~\cite{text2pos}
formulates coarse cell retrieval followed by a fine matching stage. Text2Loc~\cite{text2loc}
and later work~\cite{text2locpp,cmmloc} refine both stages. Recent work brings
vision--language models to the same task~\cite{vlmloc}. Most of this work follows a retrieve-then-refine design, in which language filters a set of discretized locations.
Estimating orientation together with position is established outside language-based localization. Grid-based Markov localization scores a dense pose grid against observations~\cite{markovloc}, and spatial language has served as the observation model over the viewpoints of a topological map for following natural language directions~\cite{kollar}. Camera relocalization estimates the full pose of the camera from an image~\cite{posenet,hloc}, or its planar position and orientation on a 2D map~\cite{orienternet}, and is scored under joint position-and-orientation thresholds~\cite{sattlerbench}. Our
query is a situation description, not a sensor observation.
Across all three language-based forms, the output is a referred object or a position alone. Concurrent with our work, LangLoc~\cite{langloc} estimates the position and orientation of an observer in an indoor scan from a description of the surroundings. It scores a grid of floor positions by the visibility of the mentioned objects and estimates one orientation afterwards at each of the highest-scoring positions. VantagePoint follows the retrieve-then-refine formulation and extends its output to the full $SE(2)$
pose of the described agent in indoor situated scenes, adding the orientation.
It learns the score of every candidate pose from annotated poses and keeps an orientation distribution at every candidate position.

\subsection{Orientation as a Distribution on the Circle}
Point estimates of rotation are brittle when a description is consistent with more than one
orientation. Trained toward one annotated target, they average the plausible orientations
into a value that matches none~\cite{implicitpdf}. Parametric densities on the rotation group model this uncertainty
explicitly, through Bingham~\cite{bingham,deepbingham} and
matrix-Fisher~\cite{matrixfisher} distributions. Each fixes the number of modes in advance, and
the matrix-Fisher density is unimodal.
Implicit-PDF~\cite{implicitpdf} instead scores orientations densely over $SO(3)$, learning a
non-parametric density from a single pose label per image and decoding by mode search.
Successors predict the density with a hypernetwork~\cite{hyperposepdf}, with normalizing flows
on the rotation manifold~\cite{rotflow}, and on a hierarchical grid~\cite{spyropose}.
The last of these covers full $SE(3)$, position included, conditioned on an image.
Work on directional statistics in deep networks~\cite{ddstats}
makes the complementary point that a unimodal density
cannot represent an orientation that remains
ambiguous between opposing directions, motivating a multimodal density.
One such density on the circle is the generalized von Mises density from the same field~\cite{gvonmises}.
Its logarithm is a truncated Fourier series,
and related work parameterizes the
density itself by a Fourier series~\cite{fourierhead}.
Situated
estimators have adopted these tools only partially. SIG3D~\cite{sig3d} regresses an
orientation per scene token, and \citet{view2cap} classify a rotation bin per
object anchor with one-hot targets. Each commits the value at its selected unit. Neither
exposes the orientations a description leaves open.
Loc3R-VLM~\cite{loc3rvlm} estimates a binned orientation distribution with soft targets, but decodes it by its circular mean and ties it to its own estimated standpoint, not to the alternatives a description allows. Like
Implicit-PDF~\cite{implicitpdf}, VantagePoint learns an orientation density from the single
annotated pose and decodes by its modes rather than its mean. It
departs in where the density is defined, conditioning a
circular density on every candidate position rather than one density per
image or per query.
Orientation is thus
estimated only where the description supports standing.

\section{Method}
VantagePoint estimates the situation in two stages (Figure~\ref{fig:pipeline}), a coarse compatibility field over
all candidate poses and a reranker over the candidates decoded from it.

\subsection{Problem Formulation}
Given a scene $S$ and a situation description $T$, the task is to estimate the
situation, the pose
$u = (x, \psi) \in SE(2)$ from which the described relations hold, where $x$ is the planar position of the described agent in the scene, its standpoint, and $\psi \in [-\pi, \pi)$ is the orientation. We represent the scene as $N$
bird's-eye-view (BEV) cells $\{(f_i, c_i, z_i)\}_{i=1}^{N}$, following a prior situated
system~\cite{sig3d}. Here $f_i$ is a frozen open-vocabulary
feature~\cite{clip,lseg,openscene}, $c_i$ is the planar coordinate of the cell, and $z_i$
is the mean height of the points pooled into the cell.
The formulation assumes
a gravity-aligned scan with a single floor level, so the pose
is planar.
The candidate set is a bounded enumeration
$\mathcal{U} = \mathcal{X}_{\mathrm{lat}} \times \Psi$, where $\mathcal{X}_{\mathrm{lat}}$ is a
uniform planar lattice over the extent of the scene, not restricted to free space, and $\Psi$ a
uniform discretization of the
circle.
Each description carries a single annotated pose $g = (x_g, \psi_g)$.

\subsection{Coarse Compatibility Field}

\begin{figure}[t]
\centering
\includegraphics[width=\columnwidth]{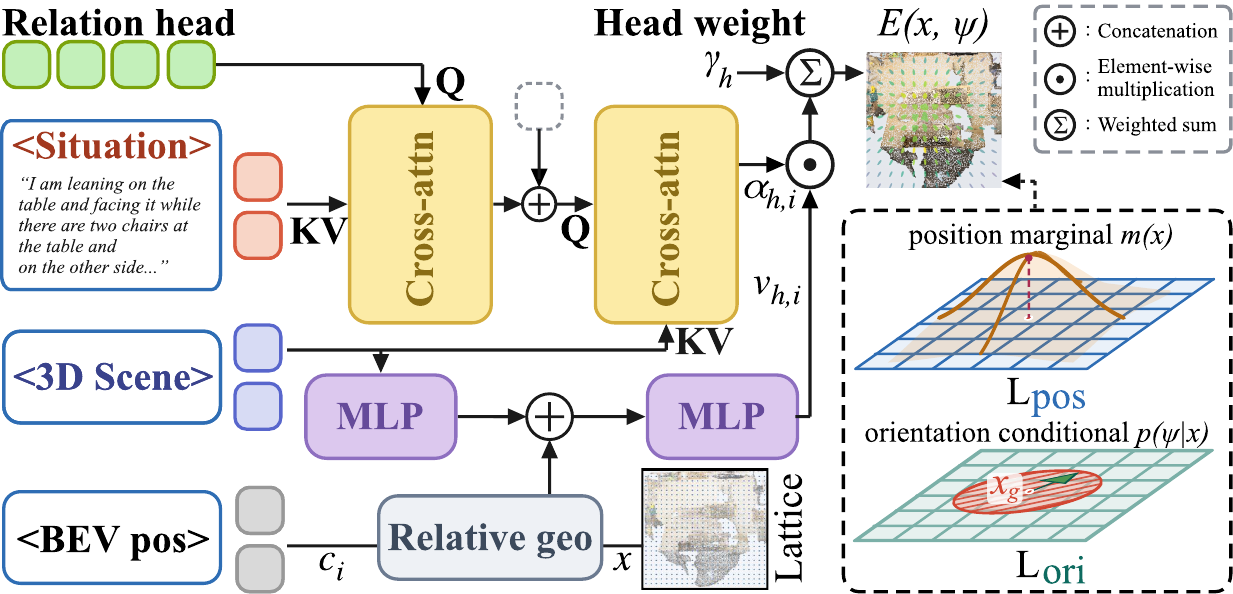}
\setcounter{figure}{2}%
\caption{Overview of the coarse compatibility field. Relation and support
queries attend the BEV cells, and a shared network maps each cell-candidate pair to
circular-harmonic coefficients. Supervision is factorized, position
everywhere and orientation only in a band around the annotation.}
\label{fig:field}
\end{figure}

We construct a compatibility field $E_\theta(x, \psi \mid T, S)$ scoring every candidate
pose (Figure~\ref{fig:field}). Description and scene interact once, leaving a small
geometric evaluation per candidate.

We encode the description with a pretrained sentence encoder~\cite{sbert,mpnet}, frozen except for its final layer.
The encoded description enters the field through $R$ relation heads.
Each cross-attends the
description tokens with a learned query, giving one summary per head. A
linear projection maps each summary to a scene query $q_h \in \mathbf{R}^{d_k}$. A
support head adds a learned scene query $q_{R+1}$ that does not depend on the
description. It enters the weighted sum over heads, so it acts as a log-prior from
the scene alone.
The $R{+}1$ scene queries attend
projections $k_i = W_k f_i$ of the cell features, and the attention
$\alpha_{h,i} \propto \exp\!\big( q_h^{\top} k_i / \sqrt{d_k} \big)$ is normalized over
the $N$ cells. This attention produces weights only.
A cell then enters the score of a candidate only
through its geometry relative to that candidate. The cell-candidate encoding comprises the range
$\Vert c_i - x\Vert$, the height $z_i$, and the cell feature $f_i$. A small shared network maps
this encoding to circular-harmonic coefficients $\tilde a_{h,i,0}$ and
$\{\tilde a_{h,i,k}, \tilde b_{h,i,k}\}_{k\le L}$ expressed relative to the direction
$\omega_i(x)$ of $c_i$ from $x$. The angle-difference identities give one vector per head,
\[
\begin{array}{l}
v_{h,i}(x) = \bigl(\tilde a_{h,i,0},\, \{\tilde a_{h,i,k}\cos k\omega_i + \tilde b_{h,i,k}\sin k\omega_i,\\
\qquad \tilde a_{h,i,k}\sin k\omega_i - \tilde b_{h,i,k}\cos k\omega_i\}_{k\le L}\bigr) \in \mathbf{R}^{1+2L}
\end{array}
\]
in the scene frame. The coefficients therefore do not depend on the orientation $\psi$ at which the field is evaluated, and the score depends on $\psi$ only through $\omega_i(x)-\psi$, the direction of each cell as seen from the candidate pose.

The field aggregates these coefficients over cells and heads,
\begin{equation}
\big( a_0(x), \{ a_k(x), b_k(x) \}_{k \le L} \big) =
\textstyle\sum_h \gamma_h \sum_i \alpha_{h,i} v_{h,i}(x),
\label{eq:agg}
\end{equation}
with learned head gains $\gamma_h$. These coefficients define the score at every
orientation in closed form,
\begin{equation}
E_\theta(x, \psi) = a_0(x) + \textstyle\sum_{k \le L}
\big( a_k(x) \cos k\psi + b_k(x) \sin k\psi \big).
\label{eq:harmonics}
\end{equation}

\subsection{Orientation as a Circular Density}
Normalizing Equation~\ref{eq:harmonics} over the discrete grid $\Psi$ yields, at every position,
a categorical distribution over orientation bins,
\begin{equation}
p_\theta(\psi \mid x) \;=\;
\frac{\exp E_\theta(x, \psi)}{\textstyle\sum_{\psi' \in \Psi} \exp E_\theta(x, \psi')}.
\label{eq:cond}
\end{equation}
Its logarithm is, up to normalization, the truncated Fourier series of
Equation~\ref{eq:harmonics}, which is defined at every angle, so the distribution can be
evaluated on any finer grid without sampling.

\subsection{A Factorized Position--Orientation Objective}
\label{sec:factobj}
A single annotated pose $g$ supervises the field over all candidates. The standard joint objective
places the same orientation target at every position. We instead supervise
the two factors of
$p_\theta(x, \psi) = p_\theta(x)\, p_\theta(\psi \mid x)$ separately, contrasting
position over the whole scene and supervising orientation only near $g$.

\paragraph{Position term.} We score a position by pooling the field over the circle,
$m_\theta(x) = \log \sum_{\psi \in \Psi} \exp E_\theta(x, \psi)$,
a smooth maximum that, once normalized, is also the position marginal of the joint softmax
of the field. Positions compete through a softmax over a candidate pool $\mathcal{X}$,
\begin{equation}
p_\theta(x) \;=\;
\frac{\exp m_\theta(x)}{\textstyle\sum_{x' \in \mathcal{X}} \exp m_\theta(x')}.
\label{eq:pos}
\end{equation}
The pool comprises the positions of $\mathcal{X}_{\mathrm{lat}}$, randomly subsampled at
each update, and the annotated position $x_g$. Evaluation and decoding score the full
lattice. The position loss is the cross-entropy
\begin{equation}
\begin{array}{c}
\mathcal{L}_{\mathrm{pos}} \;=\; -\textstyle\sum_{x \in \mathcal{X}} t(x) \log p_\theta(x),
\\[4pt]
t(x) \propto \exp\!\big( -\Vert x - x_g \Vert / \sigma_{\mathrm{pos}} \big),
\end{array}
\label{eq:posloss}
\end{equation}
with the soft target $t(x)$ normalized over the pool. This loss depends
on $E_\theta$ only through the pooled score
$m_\theta(x)$, so the gradient at a position is proportional to its conditional
$p_\theta(\psi \mid x)$ and carries no dependence on the annotated orientation.

\paragraph{Orientation term.} The annotated orientation $\psi_g$ is valid at the annotated
standpoint. Away from it, the orientation that the description implies rotates with the
standpoint, so $\psi_g$ is a mis-specified target there. We therefore apply
orientation supervision only on the band
$\mathcal{B}(g) = \{x : \Vert x - x_g \Vert \le b\}$ around the annotation:
\begin{equation}
\mathcal{L}_{\mathrm{ori}} \;=\;
-\textstyle\sum_{x \in \mathcal{B}(g)} w(x)
\textstyle\sum_{\psi \in \Psi} t_g(\psi) \log p_\theta(\psi \mid x),
\label{eq:ori}
\end{equation}
with the orientation target the wrapped analogue of the position target,
\begin{equation}
\begin{array}{c}
t_g(\psi) \propto \exp\!\big( -d_{\mathrm{arc}}(\psi, \psi_g) / \sigma_{\mathrm{ori}} \big),
\\[4pt]
w(x) \;=\; t(x) \,/\, \textstyle\sum_{x' \in \mathcal{B}(g)} t(x'),
\\[4pt]
d_{\mathrm{arc}}(\psi, \psi') \;=\; \min\!\big( |\psi - \psi'|,\; 2\pi - |\psi - \psi'| \big),
\end{array}
\label{eq:oritarget}
\end{equation}
with $t_g$ normalized over $\Psi$, $d_{\mathrm{arc}}$ the arc distance on the circle,
and the cell weights $w(x)$ the position targets renormalized over the band.
Outside the band the orientation conditional receives
no supervision of either sign. The objective thus gates the orientation supervision to the band.
Like the attribute heads of dense detection~\cite{centernet}, the orientation conditional is supervised only near the annotation.
Unlike \citet{view2cap}, who confine the position offset as well as the rotation bin,
the band bounds the orientation conditional alone,
while the position marginal competes over every standpoint of the scene.
The total objective is
$\mathcal{L} = \mathcal{L}_{\mathrm{pos}} + \beta\, \mathcal{L}_{\mathrm{ori}}$,
with weight $\beta$ on the orientation term.
The decomposition re-expresses the joint distribution of the model. Only the
supervision changes.
A joint objective cannot express this supervision. Outside the band it must still place an orientation target, and
the uniform target is the maximum-entropy one it can place.

\subsection{Marginal Decoding: Position Peaks with Orientation Alternatives}
We decode candidates along the same factorization. The field is scored on the full
candidate set $\mathcal{U}$ of the problem formulation.
Non-maximum suppression on the
marginal surface $m_\theta(x)$ yields $M$
position peaks $\hat{x}_1, \dots, \hat{x}_M$. Because suppression operates on positions,
the $M$ peaks are distinct positions rather than orientation variants of one strong position. We then assign each peak $H$ orientations, the mode of its
conditional $p_\theta(\psi \mid \hat{x}_m)$ and the $H{-}1$ strongest remaining orientations at
sufficient angular separation from the orientations already selected.
This yields
$K = HM$ candidate poses. We score each candidate for the next stage by recombining the two
factors, $s(x, \psi) = m_\theta(x) + \log p_\theta(\psi \mid x)$.
This score equals the log of the joint density plus a term that is the same for every pose in a scene.

\subsection{Cross-Encoder Reranking}

\begin{figure}[t]
\centering
\includegraphics[width=\columnwidth]{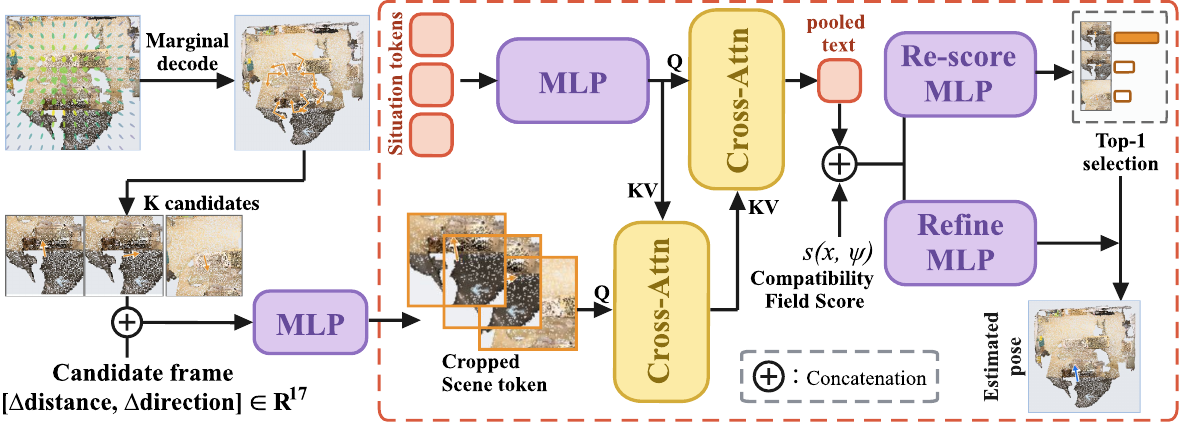}
\setcounter{figure}{3}%
\caption{The cross-encoder reranker. Each candidate pose becomes a crop of the
nearest cells, re-expressed in the frame of that pose. Cascaded cross-attention against the
description yields a relevance score and a bounded refinement.}
\label{fig:reranker}
\end{figure}

A second-stage cross-encoder $r_\phi$ rescores the $K$ candidate poses
(Figure~\ref{fig:reranker}), as is standard in retrieval reranking~\cite{monobert}. Each candidate is a crop of the nearest scene cells, their
coordinates re-expressed as ranges and directions relative to the candidate pose
$(x, \psi)$. The cross-encoder adapts the cascaded cross-attention of
\citet{text2loc}. The crop cells attend the description tokens, and the
description tokens attend the crop. The pooled description state then yields the relevance
score. The description tokens are reused frozen from the coarse stage through a learned
input projection, so this stage trains the cross-encoder alone.
We train pointwise, minimizing for each candidate $u_k$ a binary cross-entropy between $r_\phi(u_k \mid T, S)$ and a soft relevance label $y_k$.
The label decays with the position error
$\Delta_{\mathrm{pos}}$ and orientation error $\Delta_{\psi}$ of the candidate to the annotated
pose, $y_k = \exp\!\big( -\Delta_{\mathrm{pos}} / \tau_{\mathrm{pos}} -
\Delta_{\psi} / \tau_{\psi} \big)$, with decay scales $\tau_{\mathrm{pos}}$ and
$\tau_{\psi}$.

We condition the reranker on the field score $s(x, \psi)$, as \citet{scoreinject} do with a
textual encoding, through a scalar input feature standardized within the candidate set.
Alongside its score, the reranker refines each candidate in the style of the matching-free
refinement of \citet{text2loc}, predicting a planar offset bounded to the position target
width $\sigma_{\mathrm{pos}}$ and an orientation residual bounded to
$\sigma_{\mathrm{ori}}$.
Both are produced through a bounded activation and are
supervised toward the annotated pose only for candidates already close to it. %

\newpage
\section{Experiments}

\subsection{Setup}
\paragraph{Datasets.} We evaluate on two situated benchmarks built over ScanNet~\cite{scannet} scans.
SQA3D~\cite{sqa3d} is our primary benchmark, with 650 scenes, $\sim$20.4k situation
descriptions, and 33.4k questions. Its test split carries 3{,}519 questions over 719
situations, where a situation is a unique description and pose pair of the released task
files. MSQA-ScanNet~\cite{msqa} provides a second, larger corpus for cross-dataset transfer, with 827 test questions over 807 unique situation instances under the same convention. Appendix~\ref{sec:protocol} relates these counts to the totals that the two corpus papers report.

\paragraph{Metrics.} The questions of one situation share its pose, so we report accuracies per situation, avoiding pseudo-replication across
questions that share a standpoint.
Weighting by questions instead changes our values by
at most $0.2$ points on SQA3D.
The per-axis metrics follow SQA3D, position accuracy in the $x$--$y$ plane
(Acc@0.5m/1.0m) and yaw accuracy (Acc@$15^{\circ}$/$30^{\circ}$). A situation is usable
only when both axes are correct, so our primary metric is the joint accuracy $\mathrm{J}$
at a loose ($1.0$\,m and $30^{\circ}$) and a tight
($0.5$\,m and $15^{\circ}$) threshold.
We abbreviate the loose and tight joint accuracy J$_{\mathrm{l}}$ and
J$_{\mathrm{t}}$.
The analysis uses the exact decomposition
$\mathrm{J}=\mathrm{Loc.}\times\mathrm{Cond.}$, which factors joint accuracy into position
accuracy (Loc.) and the orientation accuracy among correctly located situations (Cond.).

\paragraph{Protocol.} ``Random'' rows are uniform chance over the cells of the scene grid and
the circle, estimated by sampling.
In tables, ``n/r'' marks a value not reported, and ``Est.\ params''
counts the trainable parameters of the estimation side only, including the finetuned
text-encoder layer. Bold marks the highest joint accuracy in each table.
\emph{Single} supervises orientation at one position only, the annotated pose in our
field and the estimated token in the estimation stack of Section~\ref{sec:xfer}.
In our field this is the $b{=}0$ endpoint of the band.
\emph{Gated}, the setting of the method, supervises it within a metric band around the annotation. \emph{Ungated} supervises it at every position.
VantagePoint trains with the band $b{=}0.5$\,m on a $36$-bin orientation grid.
Validation tables report means over six training seeds unless stated otherwise, and $\pm$
denotes the standard deviation over seeds.
In Tables~\ref{tab:facplace} and~\ref{tab:xfer} every setting is trained from the same six seeds, so the
settings are compared seed by seed, and Appendix~\ref{sec:gating} gives the paired differences and the per-seed values.
The appendix also provides implementation details, further experiments and analyses, and qualitative results.

\subsection{Situation Estimation on SQA3D}
\label{sec:main}

\begin{table*}[t]
\centering
\small
\begin{tabular}{@{\hspace{4.5pt}}l@{\hspace{16pt}}c@{\hspace{9pt}}c@{\hspace{9pt}}c@{\hspace{9pt}}c@{\hspace{9pt}}c@{\hspace{9pt}}c@{\hspace{9pt}}c@{\hspace{4.5pt}}}
\toprule & Est.\ & \multicolumn{2}{@{}c@{\hspace{9pt}}}{Position} & \multicolumn{2}{@{}c@{\hspace{9pt}}}{Orientation} & \multicolumn{2}{@{}c@{\hspace{4.5pt}}}{Joint} \\
 & params & @0.5m & @1.0m & @$15^{\circ}$ & @$30^{\circ}$ & tight & loose \\
\midrule
Random                       & ---  &  4.9 & 17.5 &  8.2 & 16.6 & 0.4 & 2.9 \\
SQA3D~\cite{sqa3d}$^{\dagger}$          & n/r  &  9.5 & 29.6 &  8.7 & 16.5 & n/r & n/r \\
SQA3D (separate)$^{\dagger}$            & n/r  & 10.3 & 31.4 & 17.1 & 22.8 & n/r & n/r \\
3D-VisTA~\cite{threedvista}$^{\dagger}$ & n/r  & 11.7 & 34.5 & 16.9 & 24.2 & n/r & n/r \\
SIG3D (published)~\cite{sig3d} & n/r & 27.4 & 59.1 & 28.7 & 42.5 & n/r & n/r \\
SIG3D (repro.\ by \citeauthor{view2cap}) & n/r & 16.8 & 35.2 & 23.4 & 26.3 & n/r & n/r \\
\citet{view2cap}             & n/r  & 17.4 & 36.9 & 24.1 & 28.5 & n/r & n/r \\
Loc3R-VLM~\cite{loc3rvlm}    & n/r  & 42.6 & 75.9 & 38.4 & 63.0 & n/r & n/r \\
\midrule
SIG3D (our re-impl.), published recipe & 74.5M & 35.1$\pm$1.8 & 57.3$\pm$1.1 & 16.2$\pm$0.5 & 30.3$\pm$1.0 & 7.8$\pm$0.9 & 21.2$\pm$0.4 \\
SIG3D (our re-impl.), selected configuration & 74.5M & 33.9$\pm$0.6 & 58.0$\pm$1.0 & 19.5$\pm$2.3 & 32.8$\pm$2.4 & 9.1$\pm$1.4 & 23.3$\pm$1.9 \\
VantagePoint (ours)          & 8.0M & 37.0 & 56.6 & 26.4 & 37.3 & \textbf{15.7} & \textbf{28.1} \\
\bottomrule
\end{tabular}
\setcounter{table}{0}%
\caption{Situation estimation on the SQA3D test split (\%).
$^{\dagger}$Measured by \citet{sig3d}. ``SQA3D (separate)'' is the situation head trained
with the answering objective disabled.
}
\label{tab:test}
\end{table*}

Table~\ref{tab:test} compares VantagePoint with prior systems on the test split.
Loc3R-VLM~\cite{loc3rvlm} is a video VLM that consumes 2D frame sequences on a
7B-parameter backbone, whereas the other rows estimate from 3D scans. We list it as the
strongest reported result rather than as a comparable baseline.
The bottom block is the controlled comparison.
Our re-implementation follows the published SIG3D architecture and training
configuration on the frozen open-vocabulary BEV representation that system uses.
The baseline and VantagePoint consume the identical scene tensor, so the comparison
isolates the situation estimator.
Table~\ref{tab:test}
reports both versions of our re-implementation, the published recipe over three training seeds
and the selected configuration over five. The selected configuration retains the answering
objective and selects its checkpoint by joint accuracy.

Against our re-implementation under its published recipe, VantagePoint improves every orientation and
joint measure at comparable position accuracy
(Table~\ref{tab:test}).
VantagePoint also exceeds the selected configuration of the baseline on every orientation and joint measure on every seed.

\begin{table}[t]
\centering
\small
\begin{tabular*}{\columnwidth}{@{}l@{\extracolsep{\fill}}c@{\extracolsep{0pt}\hspace{6pt}}c@{\hspace{6pt}}c@{\hspace{6pt}}c@{\hspace{6pt}}c@{\hspace{6pt}}c@{}}
\toprule
 & \multicolumn{3}{@{\hspace{3pt}}c@{\hspace{6pt}}}{Loose} & \multicolumn{3}{@{}c@{\hspace{3pt}}}{Tight} \\
\cmidrule(lr{\dimexpr\cmidrulekern+3pt\relax}){2-4}\cmidrule(l{\dimexpr\cmidrulekern-3pt\relax}r){5-7}
 & Loc.\ & Cond.\ & J & Loc.\ & Cond.\ & J \\
\midrule
SIG3D (our re-impl.)  & 56.6 & 36.6 & 20.7  & 33.5 & 21.6 & 7.2 \\
VantagePoint (ours)   & 56.6 & 49.6 & \textbf{28.1} & 37.0 & 42.5 & \textbf{15.7} \\
\bottomrule
\end{tabular*}
\setcounter{table}{1}%
\caption{Decomposition of joint accuracy on the SQA3D test split (\%).
Loc.\ is position accuracy, and Cond.\ is orientation accuracy among correctly located
situations.
}
\label{tab:coupling}
\end{table}

\paragraph{The gain resides in the conditional.} Per-axis orientation accuracy counts a
pose as correct even from the wrong position, provided its orientation matches the annotation.
Table~\ref{tab:coupling} decomposes joint accuracy into its two factors, with the baseline at the
first seed of its published recipe. The improvement is concentrated in the conditional factor.
Position accuracy at the loose threshold is identical to that of the baseline, so at the loose threshold the entire
joint gain comes from orientation given position. At the tight threshold the conditional
factor nearly doubles.
Even on the situations that both systems locate correctly, VantagePoint retains the
conditional gain at both thresholds.

\paragraph{Reproduction of the baseline.} The re-implementation exceeds the published position
accuracy at $0.5$\,m and reproduces it at $1.0$\,m, but it does not reach the published orientation.
Neither
additional seeds nor another configuration closes this gap, and the independent reproduction of \citet{view2cap} also remains far below the published
orientation (Appendix~\ref{sec:baseline}).
We note that the published orientation
remains above that of VantagePoint. Since no reproduction reaches it, our comparisons concern
the re-implementation.

\paragraph{Parameter accounting.} VantagePoint trains $9\times$ fewer parameters than
the baseline, 8.0M against 74.5M. The baseline is further trained through the answering
objective of a frozen $\sim$3B-parameter LLM. Each total includes one finetuned text-encoder
layer of identical shape (7.1M). The remainder is 0.87M for the compatibility field and the
reranker, against 67.4M for the attention stacks and heads of the baseline, a $77\times$ difference.

\subsection{Objective Analysis}
\label{sec:hier}

\begin{table}[t]
\renewcommand{\arraystretch}{1.0236}
\centering
\small
\begin{tabular*}{\columnwidth}{@{}l@{\extracolsep{\fill}}c@{\hspace{5pt}}c@{\hspace{5pt}}c@{\hspace{5pt}}c@{\hspace{5pt}}c@{}}
\toprule
Objective & $|\Psi|$ & @0.5m & @$30^{\circ}$ & J$_{\mathrm{t}}$ & J$_{\mathrm{l}}$ \\
\midrule
Factorized, gated    & 12 & 20.3$\pm$1.2 & 31.5$\pm$1.4 & 7.6$\pm$0.8 & \textbf{18.4}$\pm$1.1 \\
(VantagePoint field) & 36 & 20.7$\pm$1.3 & 31.4$\pm$1.7 & \textbf{7.7}$\pm$0.8 & 17.9$\pm$1.4 \\
Factorized, ungated  & 12 & 21.0$\pm$1.4 & 30.6$\pm$0.9 & 5.4$\pm$0.5 & 16.8$\pm$1.3 \\
                     & 36 & 21.0$\pm$1.2 & 30.7$\pm$0.9 & 5.4$\pm$0.5 & 16.9$\pm$1.2 \\
Joint, gated         & 12 & 22.7$\pm$1.6 & 27.9$\pm$1.6 & 6.7$\pm$1.2 & 14.8$\pm$1.1 \\
                     & 36 & 21.8$\pm$1.1 & 26.8$\pm$1.5 & 5.7$\pm$0.8 & 14.3$\pm$1.0 \\
Joint, ungated       & 12 & 21.7$\pm$0.9 & 30.5$\pm$1.4 & 6.0$\pm$1.0 & 17.1$\pm$1.1 \\
                     & 36 & 20.8$\pm$0.9 & 29.1$\pm$1.2 & 4.9$\pm$0.8 & 15.6$\pm$1.1 \\
\bottomrule
\end{tabular*}
\setcounter{table}{2}%
\caption{Factorization, gating and the orientation grid at the field stage, before reranking, on the SQA3D validation split (\%).
$|\Psi|$ is the number of orientation bins in training. The joint, gated setting places a
uniform orientation target outside the band.
}
\label{tab:facplace}
\end{table}

\paragraph{Factorization and gating.} The objective couples two choices, the chain-rule parameterization and the gating. Table~\ref{tab:facplace}
separates them on two orientation grids. The number of orientation bins sets the angular
resolution at which orientation is supervised. Before reranking, the joint objective attains higher
joint accuracy on the coarser grid than on the finer one, so the $36$-bin grid of
VantagePoint provides the controlled comparison and the
$12$-bin grid the stronger joint objective.
Without a gate, the two objectives differ only in the orientations at which the joint objective
scores its candidates, and they coincide once it scores every candidate over the full grid.
The gate is the component that distinguishes them.

On the $36$-bin grid, the gated factorized objective
attains higher joint accuracy than every joint setting at both thresholds.
Seed by seed, it is higher than the two joint settings of this grid in $23$ of the $24$ comparisons of joint accuracy and equal in the remaining one (Appendix~\ref{sec:gating}).
It attains higher loose joint accuracy and higher orientation accuracy at $30^{\circ}$ than the gated joint objective at both grids.
At both grids, the gate
increases tight joint accuracy under the factorized objective,
whereas under the joint objective the same gate
reduces orientation accuracy at $30^{\circ}$ and loose joint accuracy.
The uniform target that the joint objective places outside the band (Section~\ref{sec:factobj}) lowers accuracy
even when every other term is held fixed (Appendix~\ref{sec:objective}).
On the $36$-bin grid, the candidates that the
gated factorized field passes to the second stage
also contain a pose that is correct at the
loose threshold more often
than those of either joint objective (Appendix~\ref{sec:density}).

\begin{table}[t]
\renewcommand{\arraystretch}{1.0820}
\centering
\small
\begin{tabular*}{\columnwidth}{@{}l@{\extracolsep{\fill}}c@{\extracolsep{0pt}\hspace{6pt}}c@{\hspace{6pt}}c@{\hspace{6pt}}c@{\hspace{6pt}}c@{\hspace{6pt}}c@{}}
\toprule
 & \multicolumn{3}{@{\hspace{3pt}}c@{\hspace{6pt}}}{Loose} & \multicolumn{3}{@{}c@{\hspace{3pt}}}{Tight} \\
\cmidrule(lr{\dimexpr\cmidrulekern+3pt\relax}){2-4}\cmidrule(l{\dimexpr\cmidrulekern-3pt\relax}r){5-7}
 & Loc.\ & Cond.\ & J & Loc.\ & Cond.\ & J \\
\midrule
\multicolumn{7}{@{\hspace{3pt}}l@{}}{6-D regression} \\
\quad single      & 53.8 & 42.0 & 22.6 & 32.3 & 25.9 &  8.3 \\
\quad gated       & 53.7 & 43.3 & 23.3 & 32.3 & 28.7 &  9.3 \\
\quad ungated     & 52.7 & 39.0 & 20.6 & 31.7 & 23.2 &  7.4 \\
\midrule
\multicolumn{7}{@{\hspace{3pt}}l@{}}{Yaw-bin classification} \\
\quad single      & 52.9 & 48.3 & 25.5 & 31.7 & 47.7 & 15.1 \\
\quad gated       & 53.3 & 52.6 & \textbf{28.0} & 31.5 & 51.3 & \textbf{16.1} \\
\quad ungated     & 53.0 & 47.5 & 25.1 & 31.9 & 47.5 & 15.1 \\
\bottomrule
\end{tabular*}
\setcounter{table}{3}%
\caption{Gating of orientation supervision on a SIG3D-style estimation stack, on the SQA3D
validation split (\%).
}
\label{tab:xfer}
\end{table}

\paragraph{Effect of the band.}
We vary the band $b$ of Equation~\ref{eq:ori} from
the single gate to ungated and carry each setting through the full system (Appendix~\ref{sec:density}).

We find that the gating matters at the field stage.
There, tight joint
accuracy is flat for bands up to $0.5$\,m, the single endpoint
included, and declines as supervision extends further, down to the level of ungated supervision.
The decline is expected, since inside a wide band the orientation target is mis-specified away from the annotation (Section~\ref{sec:factobj}).
At the system level, the reranker is supervised toward the annotated pose under every setting, and it compensates for the gating differences. These differences are nonetheless present in the candidate sets that
reach the second stage,
whose tight joint coverage declines as the band widens (Appendix~\ref{sec:density}).

\subsection{Transfer Across Architectures}
\label{sec:xfer}
Whether the field-stage effect of the gating is specific to the compatibility
field is a separate question. We therefore apply the objective
to a SIG3D-style estimation stack on the same frozen
scene representation, trained for situation estimation alone with position supervision
held fixed (Table~\ref{tab:xfer}). Both heads are trained with the same band as VantagePoint, $b{=}0.5$\,m.

\begin{figure*}[t]
\centering
\includegraphics[width=\textwidth]{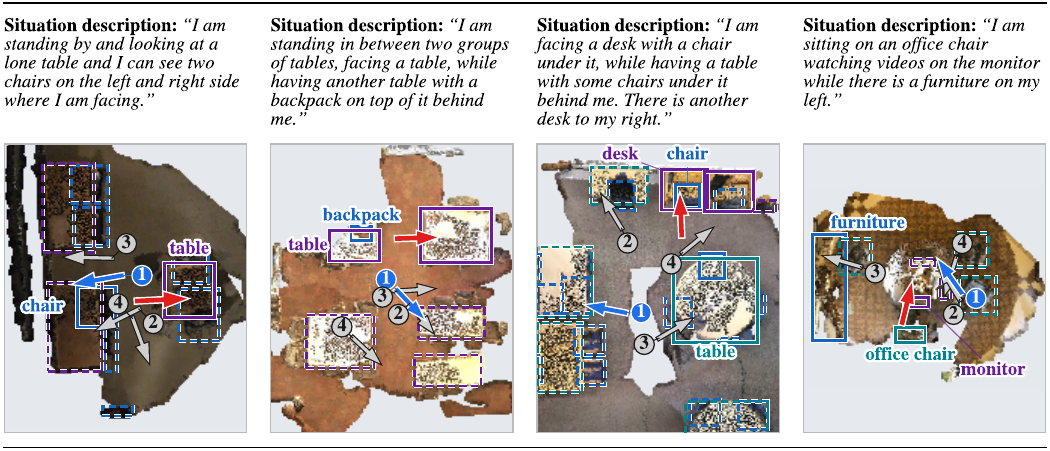}
\setcounter{figure}{4}%
\caption{Retained alternative poses on validation. Each panel shows one situation from above with its
description. The red arrow is the annotated pose, and the numbered arrows are the four highest-ranked poses
after reranking and refinement, where pose 1 is the estimate of
VantagePoint. Boxes mark the objects whose ScanNet label appears in the description. The objects nearest the annotated pose are solid, one for each mention of their label, and the others are dashed.}
\label{fig:altposes}
\end{figure*}

On both heads, gated supervision attains higher conditional orientation accuracy and higher joint
accuracy
than ungated supervision at both thresholds.
On the classification head, which classifies
orientation bins as VantagePoint does, gated supervision attains the highest joint accuracy in the table.
On this architecture, the factorized objective of VantagePoint (gated yaw-bin classification) nearly doubles tight joint accuracy over the target of the baseline itself ($6$-D
regression under the single gate), at comparable position accuracy.
Every row of
Table~\ref{tab:xfer} trains the same estimation stack, which has no second stage and $9\times$ more trainable parameters
than VantagePoint, and the rows differ only in orientation supervision.
The gain therefore comes from the orientation supervision of the factorized objective, on an architecture and at a capacity other than those of VantagePoint.

\subsection{Component Ablations}
\label{sec:ablate}

\begin{table}[t]
\renewcommand{\arraystretch}{1.0432}
\centering
\small
\begin{tabular*}{\columnwidth}{@{}l@{\extracolsep{\fill}}c@{\extracolsep{0pt}\hspace{4pt}}c@{\hspace{4pt}}c@{\hspace{4pt}}c@{\hspace{4pt}}c@{}}
\toprule
 & @0.5m & @1.0m & @$15^{\circ}$ & @$30^{\circ}$ & J$_{\mathrm{l}}$ \\
\midrule
SIG3D (our re-impl.)       & 31.1 & 53.3 & 15.2 & 27.8 & 19.2 \\
\midrule
Coarse, joint              & 20.8 & 44.6 & 17.7 & 29.1 & 15.6 \\
Coarse, factorized         & 20.7 & 42.7 & 19.8 & 31.4 & 17.9 \\
+ rerank                   & 21.9 & 44.0 & 20.6 & 34.0 & 21.9 \\
+ refinement               & 29.0 & 46.9 & 23.9 & 37.4 & 25.7 \\
+ mask (= VantagePoint)    & 29.4 & 46.8 & 23.6 & 37.4 & \textbf{26.1} \\
\bottomrule
\end{tabular*}
\setcounter{table}{4}%
\caption{Ablation of design choices on the SQA3D validation split (\%).
``Coarse'' rows are the field alone, and rows marked $+$ add one component each.
The mask row masks reranker crop cells in training.
}
\label{tab:ladder}
\end{table}

Table~\ref{tab:ladder} traces the design against the baseline of Table~\ref{tab:test}, our re-implementation,
which trains its situation head jointly with its answering objective on the same
pose labels. Its row is the mean over the three seeds of the published recipe.
The second stage operates on the field that VantagePoint uses.

We find that the field alone, despite its far smaller capacity, attains higher orientation accuracy than
the baseline at both thresholds.
The reranker rescores the decoded candidates and increases joint accuracy, at the loose
threshold mainly through orientation. Adding its bounded refinement, which adjusts the position
and orientation of each candidate, increases every measure. The advantage of the full system over
the baseline in joint accuracy arises in the second stage. The reranker is supervised toward
the annotated pose, and its score and refinement select and adjust among candidates that
contain a pose that is correct at the loose threshold for
$71\%$ of validation situations (Appendix~\ref{sec:density}).

\subsection{Transfer Across Datasets}
\label{sec:msqa}

\begin{table}[t]
\centering
\small
\begin{tabular*}{\columnwidth}{@{}l@{\extracolsep{\fill}}c@{\extracolsep{0pt}\hspace{4pt}}c@{\hspace{4pt}}c@{\hspace{4pt}}c@{\hspace{4pt}}c@{\hspace{4pt}}c@{}}
\toprule
 & @0.5m & @1.0m & @$15^{\circ}$ & @$30^{\circ}$ & J$_{\mathrm{t}}$ & J$_{\mathrm{l}}$ \\
\midrule
Random                      &  4.1 & 14.9 &  8.3 & 16.6 & 0.4 &  2.5 \\
\midrule
\multicolumn{7}{@{\hspace{2pt}}l@{}}{Zero-shot, trained on SQA3D} \\
\quad SIG3D stack           & 11.2 & 32.1 &  9.9 & 18.3 & 1.5 &  6.5 \\
\quad + our objective       & 13.6 & 33.0 & 15.7 & 23.5 & 3.2 & 11.0 \\
\quad VantagePoint          & 12.9 & 36.4 & 13.3 & 23.8 & 3.2 & 12.3 \\
\midrule
\multicolumn{7}{@{\hspace{2pt}}l@{}}{Retrained on MSQA-ScanNet} \\
\quad SIG3D stack           & 21.8 & 38.9 & 10.5 & 20.8 & 3.9 & 10.1 \\
\quad + our objective       & 20.9 & 39.3 & 15.7 & 25.4 & \textbf{6.2} & \textbf{16.0} \\
\quad VantagePoint          & 17.2 & 34.3 & 15.2 & 26.1 & 4.6 & 14.6 \\
\bottomrule
\end{tabular*}
\setcounter{table}{5}%
\caption{Situation estimation on the MSQA-ScanNet test split (\%).
}
\label{tab:msqa}
\end{table}

The identical procedure transfers to MSQA-ScanNet~\cite{msqa}, where situation estimation has not been reported.
Table~\ref{tab:msqa} carries the first results. No scene of
this split appears in the training data of any estimator. Both corpora are ScanNet
scans, so the transfer varies the descriptions and annotations, not the sensor domain.
Each VantagePoint row reports one system, and the field and reranker of the retrained row are
each selected on validation from two seeds.
The SIG3D stack rows train the estimation stack of Table~\ref{tab:xfer} under ungated $6$-D
regression, and the rows marked $+$ train it under our objective instead. These rows are means
over three seeds zero-shot and two retrained.

Applied zero-shot, VantagePoint
exceeds random chance on every measure. Retrained with the same objective
and constants, it improves orientation and joint accuracy at both thresholds.
On the estimation stack, the objective also raises orientation and
joint accuracy at both thresholds on this dataset,
both zero-shot and after retraining.

\subsection{Retained Alternatives}
\label{sec:alternatives}
Our field often retains the annotated orientation as an
alternative. At its decoded position, the annotated orientation lies near a secondary orientation
mode rather than the primary one in about a quarter of validation situations.
The full system retains alternatives as well.
A pose that is correct at the loose threshold is among
its four highest-ranked
poses for $44\%$ of validation situations, against $26\%$ for the estimate alone (Appendix~\ref{sec:density}).
Figure~\ref{fig:altposes} shows the poses that the full system retains for four
validation situations.

\section{Discussion}
The formulation has three properties. First, VantagePoint estimates a situation and nothing else, so any system that consumes an annotated pose can consume an estimated one. Second, retrieval needs no open-world regression, since the scene bounds the candidate set and a larger scene only enlarges the lattice. Third, the output can carry more than one pose. A described situation is a region rather than a point, and usually
several standpoints satisfy it. That region has an angular counterpart. Placing a
refrigerator on the right does not fix whether it lies at $45^{\circ}$ or $90^{\circ}$,
or whether it is within reach.
A single vector or bin cannot carry those alternatives,
but a circular density can (Section~\ref{sec:alternatives}).
The factorized objective is not
specific to situated poses. It can be applied wherever two interdependent properties are supervised together:
the marginal of one is contrasted globally, and the conditional of the other is supervised
only where the first is correct. One limitation is that the band is fixed for every
description, whereas the region over which an annotated orientation remains valid varies from one
description to another. We leave a band that adapts to the description to future work. Appendix~\ref{sec:limitations} discusses further limitations of the formulation.

\section{Conclusion}
We present VantagePoint, a method that treats situation estimation
as a task in its own right rather than a byproduct of answering, casting it as situated
pose retrieval over the enumerable standpoints of the scene.
Its factorized objective supervises the chain-rule factors of the pose: the model locates, then orients. On the same frozen scene representation, VantagePoint improves orientation and joint accuracy substantially over a re-implemented situated reasoning baseline, at comparable position accuracy and with $9\times$ fewer trainable parameters, and the gain lies in orientation given position. Before reranking, the objective attains higher joint accuracy than every joint objective. It is not tied to our architecture: applied to the estimation stack of the baseline, it nearly doubles tight joint accuracy. The identical procedure transfers to a second benchmark.
Prior work ties answering quality to the situation it reasons from. We therefore treat
estimation as the object of study and measure it directly, leaving the downstream coupling to systems that consume the estimate, so that situation estimation can be studied and advanced on its own terms.

\section*{Acknowledgments}
This work was supported by the National Research Foundation of Korea (NRF) grant funded by the Korea government (MSIT) (RS-2026-25598824).

{\small
\bibliography{spr}
}

\clearpage
\appendix
\setcounter{topnumber}{3}
\setcounter{dbltopnumber}{3}
\setcounter{totalnumber}{4}
\renewcommand{\topfraction}{0.9}
\renewcommand{\dbltopfraction}{0.9}
\renewcommand{\textfraction}{0.07}
\renewcommand{\floatpagefraction}{0.75}
\renewcommand{\dblfloatpagefraction}{0.7}
\makeatletter
\setlength{\@fptop}{0pt}
\makeatother

\paragraph{Overview.} The appendix follows the order of the main paper. The list below names the contents of
each section and the sections of the main paper that it supports.

\smallskip
{\footnotesize
\setlength{\tabcolsep}{3pt}
\noindent\begin{tabular*}{\columnwidth}{@{}p{0.68\columnwidth}@{\extracolsep{\fill}}r@{}}
\toprule
Appendix section & Main paper \tabularnewline
\midrule
\raggedright\hangindent=1.3em\hangafter=1 \ref{sec:impl}\quad Implementation Details\newline
\textit{constants, training configuration, computing infrastructure} & Sec.~3, 4.1 \tabularnewline
\raggedright\hangindent=1.3em\hangafter=1 \ref{sec:protocol}\quad Protocol and Statistical Tests\newline
\textit{protocol, MSQA-ScanNet rows, weighting, paired tests, error distributions} & Sec.~4.1, 4.2, 4.6 \tabularnewline
\raggedright\hangindent=1.3em\hangafter=1 \ref{sec:baseline}\quad Baseline Reproduction and Floors\newline
\textit{reproduction of the baseline, chance floors} & Sec.~4.2 \tabularnewline
\raggedright\hangindent=1.3em\hangafter=1 \ref{sec:objective}\quad Properties of the Factorized Objective\newline
\textit{uniform target, decomposition of the gated contrast, exactness of the factorization} & Sec.~4.3 \tabularnewline
\raggedright\hangindent=1.3em\hangafter=1 \ref{sec:density}\quad The Field as a Density\newline
\textit{likelihood, multimodal conditionals, candidate-set coverage, band ablations and coverage under the gate, qualitative example, ranking check} & Sec.~4.3, 4.7, 5 \tabularnewline
\raggedright\hangindent=1.3em\hangafter=1 \ref{sec:gating}\quad Seed Evidence\newline
\textit{random seeds, seed variability, seeds of the transfer, per-seed values} & Sec.~4.3, 4.4 \tabularnewline
\raggedright\hangindent=1.3em\hangafter=1 \ref{sec:ablations}\quad Ablations and Negative Results\newline
\textit{orientation weight, reranker inputs, negative results, decode constants} & Sec.~4.5 \tabularnewline
\raggedright\hangindent=1.3em\hangafter=1 \ref{sec:range}\quad Situations Admit a Range of Poses\newline
\textit{poses that satisfy one description} & Sec.~5 \tabularnewline
\raggedright\hangindent=1.3em\hangafter=1 \ref{sec:limitations}\quad Limitations\newline
\textit{representation, reasoning, supervision, scope, answering pathway} & Sec.~5 \tabularnewline
\raggedright\hangindent=1.3em\hangafter=1 \ref{sec:qualitative}\quad Qualitative Results\newline
\textit{successful estimates, failures, reranker recoveries, retained alternative poses} & Sec.~4.2, 4.5, 4.7, 5 \tabularnewline
\bottomrule
\end{tabular*}\par}
\smallskip

\section{Implementation Details}
\label{sec:impl}
The scene input is the frozen open-vocabulary BEV cell representation of our re-implementation
of SIG3D~\cite{sig3d}, identical for the baseline and VantagePoint. A cell carries the mean of
the per-point features and positions pooled into it, and an empty cell carries its bin
center with zero features. The cells form a grid over the planar extent of the scene. The candidate lattice is
uniform over the same extent and is not masked to free space.
Table~\ref{tab:impl_constants} lists the constants of VantagePoint.
The joint row of Table~5 uses the $36$-bin grid of VantagePoint, and
Table~3, Table~\ref{tab:bandfield} and Table~\ref{tab:bandsys} report the joint
objective at both grids.
One train-only
addition applies. We add up to eight annotated standpoints from the other descriptions
of the scene to the position pool as hard negatives, excluding
candidates within $0.5$\,m and $30^{\circ}$ of the annotation as near-duplicates. Under the factorized
objective, the added standpoints are supervised like every other candidate.
The training objective uses the pose annotations alone. No semantic annotation is used at
any stage. Decoding pairs each position peak with its conditional mode, the strongest orientation at
least $90^{\circ}$ away, and the strongest remaining orientation at least $45^{\circ}$ from both.
Training, validation, and test candidates are all decoded from the single field described
in the method.

\begin{table}[t]
\renewcommand{\arraystretch}{1.0138}
\centering
\footnotesize
\setlength{\tabcolsep}{3pt}
\begin{tabular*}{\columnwidth}{@{}l@{\extracolsep{\fill}}r@{}}
\toprule
\multicolumn{2}{@{}l}{\textit{Scene representation}} \\
\quad BEV cells $N$ & $256$ ($16{\times}16$ grid) \\
\quad Cell feature dimension & $256$ \\
\midrule
\multicolumn{2}{@{}l}{\textit{Compatibility field}} \\
\quad Relation heads $R$ & $4$, plus one support head \\
\quad Circular-harmonic order $L$ & $4$ \\
\quad Key, value, and hidden width & $64$, $24$, $64$ \\
\quad Pooling of the text tokens & attention \\
\quad Trainable parameters & $175{,}306$ \\
\midrule
\multicolumn{2}{@{}l}{\textit{Objective}} \\
\quad Training lattice & $16{\times}16$ positions \\
\quad Orientation bins $|\Psi|$ in training & $36$ ($10^{\circ}$ bins) \\
\quad Lattice positions per update & $96$ of $256$ \\
\quad Position target width $\sigma_{\mathrm{pos}}$ & $0.5$\,m \\
\quad Orientation target width $\sigma_{\mathrm{ori}}$ & $15^{\circ}$ \\
\quad Orientation weight $\beta$ & $1$ \\
\quad Orientation band $b$ & $0.5$\,m \\
\midrule
\multicolumn{2}{@{}l}{\textit{Decoding}} \\
\quad Decode lattice & $24{\times}24$ positions \\
\quad Orientation bins $|\Psi|$ at inference & $72$ \\
\quad Position peaks $M$ & $8$ \\
\quad Suppression radius & $0.75$\,m \\
\quad Orientations per peak $H$ & $3$ \\
\quad Candidates $K$ & $24$ \\
\midrule
\multicolumn{2}{@{}l}{\textit{Reranker}} \\
\quad Crop & $32$ nearest cells \\
\quad Width & $128$ \\
\quad Cascaded cross-attention blocks & $2$ \\
\quad Attention heads & $4$ \\
\quad Dropout & $0.1$ \\
\quad Label scales $\tau_{\mathrm{pos}}$, $\tau_{\psi}$ & $0.5$\,m, $30^{\circ}$ \\
\quad Relevance kernel & exponential \\
\quad Crop cells masked in training & $15\%$ \\
\quad Refinement supervised within & $1$\,m of the annotation \\
\quad Gradient clipping & global norm $1$ \\
\quad Trainable parameters & $0.70$M \\
\bottomrule
\end{tabular*}
\setcounter{table}{6}%
\caption{Constants of VantagePoint.}
\label{tab:impl_constants}
\end{table}

\paragraph{Training configuration.} Table~\ref{tab:impl_training} gives the training configuration of the two
stages of VantagePoint and of the estimation stack of Table~4. The final layer of the text
encoder is finetuned in the field stage as a separate parameter group. The estimation stack
selects its checkpoint by loose joint
accuracy on validation.

\begin{table*}[t]
\renewcommand{\arraystretch}{1.1000}
\centering
\footnotesize
\setlength{\tabcolsep}{4pt}
\begin{tabular*}{\textwidth}{@{}l@{\extracolsep{\fill}}cccccc@{}}
\toprule
 & Optimizer & Weight decay & Learning rate & Schedule & Epochs & Batch \\
\midrule
Compatibility field & AdamW & $10^{-4}$ & $3{\times}10^{-4}$ & constant, no warmup & $25$ & $16$ situations \\
\quad final layer of the text encoder &  &  & $3{\times}10^{-5}$ &  &  &  \\
Reranker            & AdamW & $10^{-4}$ & $10^{-3}$ & constant, no warmup & $30$ & $8$ situations \\
Estimation stack    & AdamW & $0.05$ & $4.2{\times}10^{-5}$ & decayed at epochs $7$ and $10$ & $12$ & $24$ questions (effective) \\
\bottomrule
\end{tabular*}
\setcounter{table}{7}%
\caption{Training configuration.}
\label{tab:impl_training}
\end{table*}

\paragraph{Computing infrastructure.} Table~\ref{tab:impl_hardware} lists the hardware and the software stack.
Each run is pinned to a single card.

\begin{table}[t]
\renewcommand{\arraystretch}{1.0436}
\centering
\footnotesize
\setlength{\tabcolsep}{3pt}
\begin{tabular*}{\columnwidth}{@{}l@{\extracolsep{\fill}}r@{}}
\toprule
Graphics card & NVIDIA RTX A5000, $24$\,GB, one per run \\
Cards in the host & $4$ \\
Card driver & 580.173.02, since 27 Aug.\ 2026 580.178.04 \\
Processor & Intel Xeon Gold 6526Y, $64$ logical cores \\
Memory & $251$\,GiB \\
Operating system & Debian 12, Linux kernel 6.8.0 \\
Python & 3.10.20 \\
PyTorch & 2.5.1 (CUDA 12.1, cuDNN 9.1) \\
NumPy & 1.24.4 \\
\bottomrule
\end{tabular*}
\setcounter{table}{8}%
\caption{Computing infrastructure.}
\label{tab:impl_hardware}
\end{table}

\section{Protocol and Statistical Tests}
\label{sec:protocol}

\paragraph{Protocol.} We do all configuration and model selection on validation at the best
epoch, selecting the field by the ranking percentile of the annotated pose and the
reranker by top-1 loose joint accuracy across its seeds. We evaluate the test split once, for
VantagePoint, after every choice is frozen on validation. Published numbers are
from the test split.
The train, validation, and test splits are
scene-disjoint, with $518$, $65$, and $67$ scenes.
We will release the code, the configurations, and the per-seed values
publicly under the MIT license.

\paragraph{Dataset counts.} Both corpus papers count additional items that the released question files do not carry, paraphrase descriptions for SQA3D and question-free situations for MSQA. The released MSQA files also carry 827 test questions against the 832 that the paper reports.

\paragraph{MSQA-ScanNet.} The zero-shot row of Table~6 is the SQA3D-trained system of
Table~1, with its field and reranker unchanged, evaluated once on the MSQA-ScanNet test split. The retrained row trains the field
for $15$ epochs and the reranker for $8$ with the objective and loss constants of SQA3D. Its field is selected,
over epochs and between two seeds, by position accuracy at $1.0$\,m on validation, and its reranker from two
seeds by loose joint accuracy.

\paragraph{Weighting.} Table~1 reports per situation. Weighting per question
($n{=}3{,}519$) instead changes no cell of that table for the re-implementation or VantagePoint by more than $0.2$ points, so the choice does not affect any comparison.
Published rows in Table~1 are as printed by their sources, none of which states a
weighting, so they are not adjusted. The bound above shows the choice is immaterial
at the resolution of that table.
We compute the paired
tests per situation, since the questions of one situation share its pose
indicator. On MSQA-ScanNet the two weightings coincide to within $0.6$ points, with 827 questions
over 807 situation instances.

\paragraph{Paired tests.} Table~\ref{tab:pairedtests} compares VantagePoint with the first seed of the
published recipe of the re-implementation. All tests are situation-level exact McNemar over the 719 paired
test outcomes. At $1.0$\,m the two systems disagree on
exactly as many situations in each direction. The significant differences hold under a
Bonferroni correction across the six tests. The conditional factor of the main paper
conditions each system on its own located set. The lower block of the table restricts the comparison to the
situations both systems
locate correctly, orientation at $30^{\circ}$ under the loose location and at $15^{\circ}$ under the tight location.
Failing to reject is not equivalence, so we also bound every paired difference.
The bootstrap $95\%$ intervals resample the 719 situations with replacement and are computed exactly. By
these intervals, any lead of the re-implementation in position accuracy is at most $0.4$ points at
$0.5$\,m and $4.0$ points at $1.0$\,m. The orientation and joint
intervals exclude zero. The continuous position error also shows no heavier tail. The
position error of VantagePoint is lower by a median of $0.04$\,m
(paired Wilcoxon $p{=}0.04$), and its ninetieth percentile is $2.76$\,m, against
$2.94$\,m for the re-implementation.

\begin{table}[t]
\renewcommand{\arraystretch}{1.0538}
\centering
\footnotesize
\setlength{\tabcolsep}{2pt}
\begin{tabular*}{\columnwidth}{@{}l@{\extracolsep{\fill}}cccccc@{}}
\toprule
 & $n$ & Ours & Re-impl.\ & $\Delta$ & $95\%$ interval & $p$ \\
\midrule
@0.5m            & 719 & 37.0 & 33.5 & $+3.5$  & $[-0.4, +7.4]$  & $0.10$ \\
@1.0m            & 719 & 56.6 & 56.6 & $+0.0$  & $[-4.0, +4.0]$  & $1.0$ \\
@$15^{\circ}$    & 719 & 26.4 & 15.6 & $+10.8$ & $[+6.8, +14.9]$ & $<10^{-4}$ \\
@$30^{\circ}$    & 719 & 37.3 & 29.2 & $+8.1$  & $[+3.6, +12.5]$ & $0.0005$ \\
J$_{\mathrm{t}}$ & 719 & 15.7 & 7.2  & $+8.5$  & $[+5.6, +11.4]$ & $<10^{-4}$ \\
J$_{\mathrm{l}}$ & 719 & 28.1 & 20.7 & $+7.4$  & $[+3.5, +11.3]$ & $0.0003$ \\
\midrule
\multicolumn{7}{@{}l}{\textit{Situations both systems locate correctly}} \\
@$30^{\circ}$    & 294 & 48.3 & 35.4 & $+12.9$ & -- & $3.3{\times}10^{-4}$ \\
@$15^{\circ}$    & 149 & 42.3 & 21.5 & $+20.8$ & -- & $1.5{\times}10^{-5}$ \\
\bottomrule
\end{tabular*}
\setcounter{table}{9}%
\caption{Paired tests on the SQA3D test split (\%). $n$ is the number of paired situations, $\Delta$ the difference of
VantagePoint over the re-implementation with its bootstrap $95\%$ interval, and $p$ the value of the exact McNemar test.}
\label{tab:pairedtests}
\end{table}

\paragraph{Error distributions.} The two systems distribute their orientation error
differently, and the difference is the one a decoded density predicts against a
regressed value. Cumulatively on the test split, VantagePoint leads by $6.7$ points
within $10^{\circ}$, $10.8$ within $15^{\circ}$, $10.0$ within $22.5^{\circ}$, and
$8.1$ within $30^{\circ}$. The lead then closes to $1.8$ points within $45^{\circ}$ and
reverses to $-3.1$ within $60^{\circ}$ and $-2.8$ within $75^{\circ}$, after which the
two distributions meet by $90^{\circ}$. Median orientation error is accordingly higher
for VantagePoint, $68.3^{\circ}$ against $60.9^{\circ}$, while its mean is lower,
$67.7^{\circ}$ against $70.6^{\circ}$, and the paired difference in error magnitude is
not significant ($p{=}0.30$). An orientation regressed toward one target falls between the
orientations a description allows and is moderately wrong, which fills the middle
of the error range. Decoding the modes of a conditional instead either selects the annotated
orientation or selects an alternative, which moves mass out of that middle and
toward both ends. The per-axis thresholds of the benchmark score the sharp end, and
that is where the factorized objective acts. Position behaves the same way, with a lead
of $4.9$ points within $0.25$\,m and $3.5$ within $0.5$\,m that is zero at $1.0$\,m,
the range the refinement stage supplies.

\paragraph{Changes from the reviewed version.} The reviewed version of Table~4 printed seed 0 for every cell, except that the yaw-bin single and gated rows were means over seeds 0 to 2, and Table~4 now prints the mean over six seeds for every cell. Seeds 3 to 5 of the gated yaw-bin row were first trained with a $1.0$\,m band and then re-run at the stated $0.5$\,m. At $1.0$\,m they reach loose joint accuracy of $26.6$, $28.1$, and $27.2$, and Table~\ref{tab:transferseedsyb} lists their values at $0.5$\,m. The gated row of the regression head was trained with a $1.0$\,m band in the reviewed version, and Table~\ref{tab:transferseeds} lists those runs in its last block. Its six seeds are re-run here at the $0.5$\,m band of the classification head.
In Table~5, the reviewed version printed the baseline row at its first seed, the coarse rows over three field seeds with the joint objective on the $12$-bin grid, the $+$\,rerank and $+$\,refinement rows over three reranker seeds, and the three $+$ rows on a subset of $643$ situations. Its loose joint column read $18.1$, $17.4$, $18.0$, $21.7$, $25.8$, and $26.3$.
In the reviewed version, the zero-shot row of Table~6 was the field alone, which attained $11.5$ and $34.3$ in position accuracy, $14.4$ and $22.2$ in orientation accuracy, and $3.0$ and $9.5$ in tight and loose joint accuracy.

\section{Baseline Reproduction and Floors}
\label{sec:baseline}

\paragraph{Reproduction.} The baseline of Table~1 retrains the published SIG3D
architecture and training configuration on the frozen scene representation described
above, which is the representation that system uses and is the same for both
systems. Its attention stacks and heads total 67.4M parameters, comprising a situation-text self-attention
stack (28.4M), a text-to-scene cross-attention stack (37.8M), and smaller projections
and heads (1.2M).
We attempt to close the gap to the published orientation with eight further retraining
variants. They strengthen or vary
the backbone layout, the positional encoding, the
rotation-token selection, the pose input of the answering stream, and the loss weights.
Our published-recipe baseline is the variant that matches the published architecture and
training configuration, a rule fixed before any test evaluation, and the deviating variants
are not the published system. Each variant is a single run. To measure the seed spread, we
retrained the published recipe at two further seeds. To give the baseline its strongest
configuration, we also chose one on validation among three candidates that vary the position
target width and the architecture, and trained it at five seeds (Table~1).
It retains the answering objective, uses the optimizer settings of the estimation stack of
Table~4, and selects its checkpoint by joint accuracy on validation rather
than answer accuracy.
Across all nine runs, validation orientation spans $16.5$ to $20.9$ at $15^{\circ}$ and
$27.2$ to $33.8$ at $30^{\circ}$, and validation position at $0.5$\,m spans $29.2$ to
$35.3$. The varied choices therefore move the outcome little. Seed 0 of the published recipe
sits at
the low end of the orientation spans, and on validation VantagePoint exceeds even the strongest
variant at both orientation thresholds. These spans
are per-question training-log values. Re-evaluated per situation, the seed 0 head
attains $16.2$ and $27.1$, slightly below the span floor. Table~5 reports
this re-evaluation as the mean over the three seeds of the published recipe.
The published values are
test-split results and are not directly comparable to these validation spans. %
Neither additional seeds nor another configuration closes this
gap on the test split. The published recipe attains $16.2$ and $30.3$ on average over three
seeds, and the selected configuration $19.5$ and $32.8$ over five, while the independent
reproduction of \citet{view2cap} reports $23.4$ and $26.3$. All lie far below the published
$28.7$ and $42.5$. On position that reproduction reports
$16.8$ and $35.2$, far below ours, so neither reproduction dominates the other.
Every baseline run in Table~1 was evaluated once on the test split, and
every configuration was selected on validation alone. The two candidate configurations that
were not selected were also evaluated once and are not used.

\paragraph{Floors.} The Random row of Table~1 is a per-draw uniform
floor, position uniform over the cells of the scene grid and orientation uniform on
the circle, at 200 samples per situation. Its orientation values are within sampling error of the analytic $30/360$
and $60/360$. We
add a second and harder floor that samples the training pose prior, taking position from
the training standpoints in room-normalized coordinates mapped into the evaluation scene
and orientation from the empirical distribution of training orientations. It is $6.6$ and $22.5$ on
position and $20.3$ and $23.3$ on orientation, with joint values of $5.3$ loose and $1.4$
tight. The gain over uniform is angular and separable. Sampling the prior for orientation
alone reproduces both of its orientation values and leaves position at the uniform level,
and sampling it for position alone reproduces both of its position values and leaves
orientation at the uniform level. The training orientation distribution
is axis-aligned rather than concentrated, with eight of twelve $30^{\circ}$ bins carrying
between ten and fifteen percent each and the remaining four about one percent, which is
what raises accuracy within $15^{\circ}$ by a factor of $2.5$. VantagePoint exceeds both
floors on every measure. The re-implementation exceeds the uniform floor throughout. At
$15^{\circ}$ it remains below the prior floor on every seed of the published recipe and
approaches the floor under the selected configuration, which exceeds it on two of five
seeds. Both floors are
stable to $0.3$ points across three seeds and between 200 and 1000 samples per situation.

The reference row published with the benchmark measures a different quantity. The
localization script released with the benchmark accepts up to three predictions for a situation and scores the
closest position and the closest orientation separately~\cite{sqa3d}, and \citet{sig3d} state that each value of the row is the
closest of three random draws. A value obtained under that rule is therefore
an oracle selection over a submitted list rather than a top-1 accuracy. The published
orientation values of $22.39$ and $42.28$ are what three uniform draws attain under it.
Analytically, three uniform draws give $22.97$ and $42.13$. One draw gives $8.33$ and $16.67$,
two give $15.97$ and $30.56$, and four give $29.39$ and $51.77$. The published row therefore matches
three draws and no other number of draws. Orientation carries this argument because its
per-draw probability does not depend on the scene. Drawing three uniform samples under our
own candidate support reproduces the row, at $23.0$ and $42.1$ on orientation and $13.5$
at $0.5$\,m, the residual position difference following from the sampling support. Drawing
three samples from the training prior instead gives $48.6$ and $54.5$, well above the row,
so the row is uniform rather than prior-sampled. We report top-1 accuracy throughout. The
quantity comparable to an oracle selection over a submitted list is candidate-set
coverage, which we report below.

\section{Properties of the Factorized Objective}
\label{sec:objective}
\begin{table*}[t]
\centering
\footnotesize
\setlength{\tabcolsep}{4pt}
\begin{tabular*}{\textwidth}{@{}l@{\extracolsep{\fill}}cccccc@{}}
\toprule
Objective & @0.5m & @$15^{\circ}$ & @$30^{\circ}$ & J$_{\mathrm{t}}$ & J$_{\mathrm{l}}$ & $\Delta$J$_{\mathrm{l}}$ \\
\midrule
Joint, gated                                              & 21.8$\pm$1.1 & 17.6$\pm$0.8 & 26.8$\pm$1.5 & 5.7$\pm$0.8 & 14.3$\pm$1.0 &        \\
$+$ every candidate scored over the full orientation grid  & 21.9$\pm$0.7 & 18.8$\pm$1.4 & 27.8$\pm$1.2 & 6.0$\pm$0.7 & 14.8$\pm$0.8 & $+0.5$ \\
$+$ no supervision outside the band                        & 22.0$\pm$1.0 & 20.8$\pm$2.0 & 32.2$\pm$1.7 & 7.2$\pm$1.0 & 17.6$\pm$1.2 & $+2.7$ \\
$+$ in-band renormalization (factorized, gated)           & 20.7$\pm$1.3 & 19.8$\pm$2.0 & 31.4$\pm$1.7 & 7.7$\pm$0.8 & 17.9$\pm$1.4 & $+0.3$ \\
\bottomrule
\end{tabular*}
\setcounter{table}{10}%
\caption{Decomposition of the gated contrast at the field stage (\%). Each row changes one
term of the objective, from the gated joint objective to the factorized one, at $36$ bins.
$\Delta$J$_{\mathrm{l}}$ is the seed-matched mean change in loose joint accuracy from the row
above. J$_{\mathrm{t}}$ and J$_{\mathrm{l}}$ are tight and loose joint accuracy. Six field seeds,
SQA3D validation. $\pm$ is the standard deviation over seeds.}
\label{tab:decomp}
\end{table*}

\begin{table*}[t]
\centering
\footnotesize
\setlength{\tabcolsep}{4pt}
\begin{tabular*}{\textwidth}{@{}l@{\extracolsep{\fill}}cccccccc@{}}
\toprule
& \multicolumn{3}{c}{NLL (nats)} & \multicolumn{2}{c}{Second mode, top-1 cell (\%)} & \multicolumn{2}{c}{Second mode, annotated cell (\%)} & \\
\cmidrule(lr){2-4}\cmidrule(lr){5-6}\cmidrule(lr){7-8}
Checkpoint & Position & Orientation & Joint & Quarter & Half & Quarter & Half & Capture (\%) \\
\midrule
Uniform reference & 6.36 & 4.28 & 10.63 & -- & -- & -- & -- & -- \\
\midrule
Seed 2 (selected) & 5.72 & 3.89 & 9.61 & 71.4 & 55.8 & 70.9 & 55.5 & 27.7 \\
Seed 3            & 5.72 & 3.91 & 9.64 & 63.9 & 49.3 & 64.7 & 51.5 & 20.5 \\
Seed 4            & 5.71 & 3.88 & 9.60 & 71.2 & 56.5 & 70.0 & 54.6 & 27.1 \\
Seed 5            & 5.71 & 3.89 & 9.60 & 62.5 & 47.4 & 65.0 & 49.8 & 24.0 \\
\bottomrule
\end{tabular*}
\setcounter{table}{11}%
\caption{Density evaluation per checkpoint. Four checkpoints of the $0.5$\,m setting on validation.
NLL is the discrete negative log-likelihood of the
annotated pose on the decode lattice, and the uniform reference row is $\log 576$,
$\log 72$, and their sum. The second-mode columns give the percentage of situations
whose orientation conditional carries a second circular mode at a quarter and at half
of the primary height, at the decoded top-1 cell and at the annotated cell. The capture
column gives the percentage in which, at the decoded top-1 cell, the annotated orientation lies within
$30^{\circ}$ of a secondary mode and more than $30^{\circ}$ from the primary. Seed 2 is
the validation-selected field of the full system.}
\label{tab:density}
\end{table*}

\paragraph{The uniform target.} When the joint objective scores every candidate over
the full orientation grid, the joint cross-entropy factors cell-wise into a position
term and an orientation-conditional term. Without a gate it then equals the factorized
objective, and the two reach identical accuracy on every metric from the same seed.
If the conditional term is masked outside the band, what remains is the factorized objective,
except for the weight of the in-band term. The factorized objective renormalizes this weight over the
band through the weights $w(x)$ of the main paper. A joint objective therefore cannot be silent
outside the band, and an orientation target is required there. The uniform target of Table~3
preserves the implied position marginal and is the maximum-entropy choice for
this target.

\paragraph{Decomposition of the gated contrast.} The joint rows of Table~3
use the standard joint softmax over poses, which scores the annotated pose and each
in-scene negative at its own orientation. Three terms separate this objective from the
factorized one, and Table~\ref{tab:decomp} changes them one at a time on the same six seeds
at $36$ bins. For joint accuracy only one of them matters. Scoring every candidate over the
full orientation grid and renormalizing the in-band weights each move loose joint accuracy by
less than one point, whereas removing the uniform target outside the band raises it on every
seed, together with orientation accuracy at $30^{\circ}$, and accounts for three quarters of
the difference. The renormalization costs about a point of position and of orientation at
$15^{\circ}$ while joint accuracy holds. Because retraining from a fixed seed reproduces every
metric exactly (Random seeds, below), each step is free of run-to-run noise. The factorized
objective itself is insensitive to its training grid and reaches nearly the same joint
accuracy at $12$ and $36$ bins, gated or ungated.
Without any term held fixed, the gated factorized objective exceeds the gated joint objective in loose joint accuracy and in orientation accuracy at $30^{\circ}$ on all six
seeds at both grids.

\paragraph{Exactness of the factorization.} The two factors multiply back into the field
exactly, and we write the cancellation out because it licenses decoding and
scoring on the same quantity the objective supervises. The main paper defines the pooled
score as $m_\theta(x) = \log \sum_{\psi \in \Psi} \exp E_\theta(x,\psi)$, so the
orientation conditional is equivalently
\setcounter{equation}{7}%
\begin{equation}
p_\theta(\psi \mid x) = \exp\bigl(E_\theta(x,\psi) - m_\theta(x)\bigr).
\end{equation}
Multiplying by the position marginal $p_\theta(x)$, the softmax of $m_\theta$ over
positions, cancels $m_\theta(x)$,
\begin{equation}
\begin{array}{r@{\;}l}
p_\theta(x)\,p_\theta(\psi \mid x)
 &= \displaystyle\frac{\exp E_\theta(x,\psi)}
   {\sum_{x' \in \mathcal{X}_{\mathrm{lat}}} \exp m_\theta(x')} \\[10pt]
 &= \displaystyle\frac{\exp E_\theta(x,\psi)}
   {\sum_{(x',\psi') \in \mathcal{U}} \exp E_\theta(x',\psi')},
\end{array}
\end{equation}
where the second equality expands each $\exp m_\theta(x')$ back into its sum over $\Psi$ and
$\mathcal{U} = \mathcal{X}_{\mathrm{lat}} \times \Psi$ is the candidate set. The product is
therefore the joint softmax of the field over $\mathcal{U}$, and the factorization
introduces no approximation of the model it factorizes. Taking logarithms,
\begin{equation}
\begin{array}{l}
\log p_\theta(x) + \log p_\theta(\psi \mid x) \\[8pt]
\quad = E_\theta(x,\psi)
  - \log \displaystyle\sum_{(x',\psi') \in \mathcal{U}} \exp E_\theta(x',\psi'),
\end{array}
\end{equation}
whose subtracted term varies with the scene and not with the candidate. The field score of the main
paper, $s(x,\psi) = m_\theta(x) + \log p_\theta(\psi \mid x)$, therefore equals the
compatibility field $E_\theta(x,\psi)$ itself, and ranking candidates by $s$ ranks them by
the joint density. Training
instead normalizes the position term over the sampled pool, which is a sampled softmax
without an importance correction, so the trained marginal is a biased estimate of the
full-lattice marginal.

\section{The Field as a Density}
\label{sec:density}
\begin{table*}[t]
\renewcommand{\arraystretch}{1.0084}
\centering
\footnotesize
\setlength{\tabcolsep}{4pt}
\begin{tabular*}{\textwidth}{@{}l@{\extracolsep{\fill}}cccccc@{}}
\toprule
Band $b$ & @0.5m & @1.0m & @$15^{\circ}$ & @$30^{\circ}$ & J$_{\mathrm{t}}$ & J$_{\mathrm{l}}$ \\
\midrule
Single         & 20.2$\pm$1.6 & 43.3$\pm$0.8 & 19.9$\pm$1.3 & 31.3$\pm$1.5 & 7.8$\pm$0.6 & 18.6$\pm$1.3 \\
0.25m          & 20.4$\pm$1.3 & 42.9$\pm$0.9 & 20.2$\pm$1.4 & 31.7$\pm$1.7 & 7.8$\pm$0.5 & 18.3$\pm$1.1 \\
0.375m         & 20.8$\pm$1.3 & 42.8$\pm$1.0 & 20.4$\pm$1.5 & 31.7$\pm$1.6 & 7.8$\pm$0.7 & 18.1$\pm$1.2 \\
0.5m           & 20.7$\pm$1.3 & 42.7$\pm$1.2 & 19.8$\pm$2.0 & 31.4$\pm$1.7 & 7.7$\pm$0.8 & 17.9$\pm$1.4 \\
1.0m           & 20.1$\pm$1.4 & 43.2$\pm$1.1 & 19.8$\pm$1.2 & 31.2$\pm$1.8 & 6.2$\pm$0.6 & 17.6$\pm$0.9 \\
1.5m           & 20.4$\pm$1.2 & 44.1$\pm$0.7 & 18.9$\pm$0.6 & 30.6$\pm$1.5 & 5.4$\pm$0.6 & 16.9$\pm$0.8 \\
2.0m           & 20.2$\pm$1.3 & 44.2$\pm$0.7 & 18.7$\pm$1.4 & 30.4$\pm$1.1 & 5.3$\pm$0.5 & 16.5$\pm$0.5 \\
Ungated        & 21.0$\pm$1.2 & 44.5$\pm$0.5 & 18.7$\pm$1.5 & 30.7$\pm$0.9 & 5.4$\pm$0.5 & 16.9$\pm$1.2 \\
Joint, ungated, 12 bins & 21.7$\pm$0.9 & 44.0$\pm$1.0 & 19.0$\pm$1.6 & 30.5$\pm$1.4 & 6.0$\pm$1.0 & 17.1$\pm$1.1 \\
Joint, ungated, 36 bins & 20.8$\pm$0.9 & 44.6$\pm$0.9 & 17.7$\pm$1.5 & 29.1$\pm$1.2 & 4.9$\pm$0.8 & 15.6$\pm$1.1 \\
\bottomrule
\end{tabular*}
\setcounter{table}{12}%
\caption{Field-stage orientation-band ablation (\%). Ten settings, before reranking. The joint rows
use the ungated joint objective of Table~3 at both grids. Means and
spreads over six field seeds on the full validation split. $\pm$ is the standard deviation
over seeds.
J$_{\mathrm{t}}$ is tight joint accuracy.}
\label{tab:bandfield}
\end{table*}

\begin{table*}[t]
\centering
\footnotesize
\setlength{\tabcolsep}{4pt}
\begin{tabular*}{\textwidth}{@{}l@{\extracolsep{\fill}}cccccc@{}}
\toprule
Band $b$ & @0.5m & @1.0m & @$15^{\circ}$ & @$30^{\circ}$ & J$_{\mathrm{t}}$ & J$_{\mathrm{l}}$ \\
\midrule
Single         & 27.3$\pm$1.1 & 45.3$\pm$1.1 & 24.1$\pm$1.0 & 37.3$\pm$0.7 & 10.8$\pm$1.3 & 24.8$\pm$0.7 \\
0.25m          & 28.4$\pm$1.0 & 46.1$\pm$1.4 & 25.7$\pm$1.1 & 38.2$\pm$0.8 & 11.5$\pm$1.1 & 25.2$\pm$0.6 \\
0.375m         & 29.6$\pm$1.4 & 47.2$\pm$0.8 & 23.5$\pm$1.1 & 36.7$\pm$0.7 & 11.4$\pm$0.8 & 26.0$\pm$0.7 \\
0.5m           & 29.4$\pm$0.9 & 46.8$\pm$1.3 & 23.6$\pm$1.1 & 37.4$\pm$0.5 & 11.8$\pm$0.6 & 26.1$\pm$0.7 \\
1.0m           & 29.7$\pm$0.9 & 46.7$\pm$1.6 & 23.8$\pm$0.6 & 37.8$\pm$1.3 & 11.1$\pm$1.0 & 25.9$\pm$0.8 \\
1.5m           & 29.3$\pm$1.2 & 47.1$\pm$0.9 & 22.8$\pm$1.9 & 37.2$\pm$1.2 & 10.4$\pm$0.8 & 25.1$\pm$0.5 \\
2.0m           & 29.9$\pm$1.1 & 47.9$\pm$1.2 & 23.1$\pm$1.3 & 36.1$\pm$1.3 & 11.2$\pm$1.2 & 24.9$\pm$0.7 \\
Ungated        & 29.1$\pm$1.1 & 46.7$\pm$1.7 & 22.9$\pm$1.6 & 37.4$\pm$1.7 & 11.1$\pm$1.5 & 25.7$\pm$0.8 \\
Joint, ungated, 12 bins & 29.3$\pm$0.9 & 46.9$\pm$1.5 & 22.9$\pm$1.3 & 36.4$\pm$0.5 & 10.6$\pm$1.2 & 24.8$\pm$0.6 \\
Joint, ungated, 36 bins & 28.9$\pm$1.0 & 47.1$\pm$1.3 & 22.5$\pm$1.4 & 37.3$\pm$1.4 & 10.5$\pm$0.9 & 26.0$\pm$1.1 \\
\midrule
VantagePoint & 29.5 & 48.4 & 22.5 & 36.8 & 11.5 & 26.9 \\
\bottomrule
\end{tabular*}
\setcounter{table}{13}%
\caption{Full-system orientation-band ablation (\%).
Every setting trains six field seeds, selects the best by the ranking percentile of the
annotated pose on validation, and then trains six reranker seeds on the selected
field. Cells are means with
sample standard deviations over the reranker seeds. The last row is the validation-selected checkpoint of the $0.5$\,m
setting, the system in Table~1.
The joint rows use the ungated joint objective of Table~3 at both grids.}
\label{tab:bandsys}
\end{table*}

The field defines a density over poses, and we evaluate it as one, from the frozen
checkpoints on validation. We state the likelihood of the annotated pose, the frequency
of multimodal conditionals, and the coverage of the candidate set, give one qualitative
example, and close with a ranking check. Table~\ref{tab:density} carries the
per-checkpoint values.

\paragraph{Likelihood of the annotated pose.} The discrete negative log-likelihood of
the annotated pose under $p_\theta(x)\, p_\theta(\psi \mid x)$ on the decode lattice lies
$1.0$ nat below its uniform reference, and both factors sit below their uniform
references. Table~\ref{tab:density} carries the two factors and the joint value for
every checkpoint, and the four checkpoints agree within $0.04$ nats. The annotated pose
lies within $0.08$\,m of its nearest lattice cell on average, so the discrete
evaluation reflects the pose rather than the lattice.

\paragraph{Frequency of multimodal conditionals.} The conditional is multimodal in most
situations. Table~\ref{tab:density} gives the fraction of conditionals whose second
circular mode reaches a quarter and half of the primary height, at the decoded top-1
cell and at the annotated cell. The quarter-height fraction exceeds three fifths on
every checkpoint, and the fractions at the two cells are similar, which is
consistent with the multimodality being a property of the field rather than of the
decoded position. The capture column
gives the percentage of situations in which, at the decoded top-1 cell, the annotated orientation lies within
$30^{\circ}$ of a secondary mode and more than $30^{\circ}$ from the primary. It
exceeds a fifth on every checkpoint. In these situations the primary mode misses the annotated
orientation, and a secondary mode still retains it.

\paragraph{Candidate-set coverage.} Coverage complements top-1 accuracy, counting a
situation covered when any candidate of the set is correct on both axes. The $K{=}24$
candidate set of the field of VantagePoint covers $71.1$ loose and $31.6$ tight on validation, and
$73.7$ loose and $39.8$ tight on the candidates of the single test evaluation. After
reranking, the four highest-ranked poses of the full system cover $45.4$ loose and $23.7$
tight on validation, and $43.8$ and $23.2$ on average over its six reranker seeds. This set retains three
orientations at each of eight positions, and the
gap between coverage and top-1 accuracy is what the second stage can still recover above the top-1
candidate of the field.

\begin{figure*}[t]
\vspace{21.80pt}
\centering
\includegraphics[width=\textwidth]{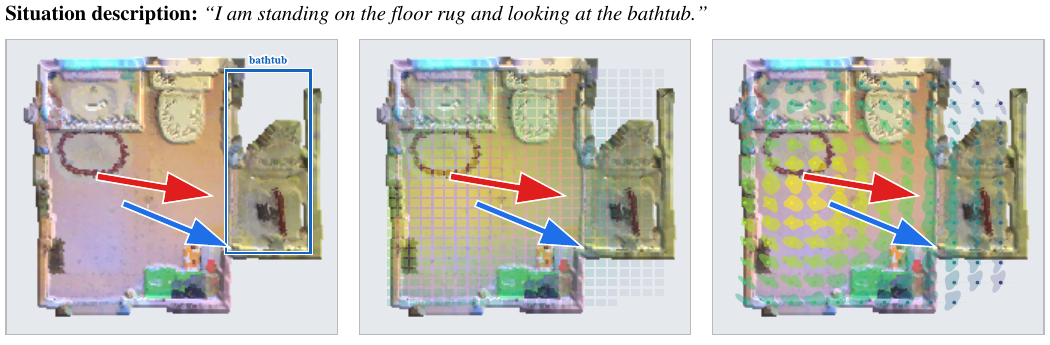}
\setcounter{figure}{5}%
\caption{A qualitative example from validation. The line above the panels quotes the
situation description. The left image shows the top-down scan with the annotated pose
in red and the estimated pose in blue,
and boxes mark the objects whose ScanNet label appears in the description.
The middle image overlays the position marginal on the
decode lattice, where brighter and more opaque cells carry more probability mass. The
right image draws the orientation conditional as a rose diagram at every other
supported cell, and each lobe extends toward likelier orientations.}
\label{fig:example}
\end{figure*}

\paragraph{Coverage under the gate.} The gate acts on the candidate set and not only on the selection made from it. We
compare the $K{=}24$ candidate sets of the settings at $36$ bins, as means over six field seeds. Under the gated factorized objective,
the set contains a pose that is correct at the loose threshold
in $70.3\%$ of situations. Under the joint objective it does so in $66.8\%$ of situations gated and in $67.8\%$ ungated. The tight joint coverage
of these three settings is $34.1$, $32.5$, and $30.8$. At both thresholds, the factorized set is higher than the
gated joint set on five of the six seeds and higher than the ungated joint set on all six. Across the eight band
settings of Table~\ref{tab:bandfield}, loose joint coverage falls from $70.3$ at $0.5$\,m to $68.5$ ungated, and tight
joint coverage falls from $34.1$ to $31.3$. The rank correlation with band width is $-0.83$ for both ($p{=}0.010$).
The set that the second stage receives is therefore lower in joint coverage when orientation supervision extends
beyond $0.5$\,m from the annotation. A second measure counts only the four highest position peaks, each with its
conditional mode. On this measure, at $36$ bins and at the loose threshold, the factorized objective exceeds the
ungated joint objective by $5.4$ points and the gated joint objective by $7.4$ points, on every seed. At the tight
threshold it exceeds them by $3.2$ and $3.3$ points, on six and five of the six seeds. Across the settings of
Table~\ref{tab:bandfield}, tight joint coverage on this measure is $15.8$ at the single gate, $15.9$ at $0.5$\,m,
$12.9$ at $1.5$\,m, and $13.4$ ungated. Top-1 tight joint accuracy in Table~\ref{tab:bandfield} declines alongside it.
Over the eight band settings the rank correlation with band width is $-0.76$ for coverage ($p{=}0.028$) and
$-0.88$ for top-1 accuracy ($p{=}0.004$). Loose joint coverage follows the same direction, from $38.8$ at the single
gate to $35.3$ ungated. Position coverage within $0.5$\,m moves the other way and rises from $44.1$ at the single gate
to $46.6$ ungated. At the system level the ten settings of Table~\ref{tab:bandsys} attain similar loose joint
accuracy, from $24.8$ to $26.1$. This similarity arises in the second stage, which removes the difference in ranking
between the fields. The reranker rescores all $24$ candidates, so it can select a correct pose that a field ranked
low, at a lower position peak or as an orientation alternative at one of the four highest peaks. The candidate sets
themselves are not equivalent: the gated factorized objective
supplies a pose that is correct at the loose threshold
more often, and ranks it higher, than either joint objective at $36$ bins.

\paragraph{Qualitative example.} Figure~\ref{fig:example} shows one situation. The
description places the agent on a floor rug looking at a bathtub. The estimated pose
falls within $0.31$\,m and $13^{\circ}$ of the annotation. The conditional at the
decoded position is bimodal, with a second mode at $0.84$ of the primary height
about $105^{\circ}$ away, and the annotation lies on the primary mode, $10^{\circ}$
from its peak. The decode keeps both orientations among the candidates.

\paragraph{Ranking check.} The retrieval formulation supports a direct ranking check. The
compatibility field places the annotated pose at percentile 0.83 against chance 0.5.
With shuffled descriptions the percentile is 0.63 (six field seeds, spreads $\le$0.005).
Both signals therefore contribute. The scene prior alone accounts for less than half of the
margin over chance, and the matched description adds the remaining $+0.20$.

\newpage
\section{Seed Evidence}
\label{sec:gating}

\paragraph{Random seeds.} A run is seeded by a single integer, which seeds the Python,
NumPy, and PyTorch generators together before any model is built. The system-stage
ablations use the consecutive integers $0$ to $5$ for both stages.
The field-stage ablation of Table~\ref{tab:bandfield} and the factorization table
(Table~3) use six field seeds, $0$ to $5$, per setting.
Deterministic kernels are not enforced. Retraining a field from the same seed on the same
hardware nevertheless yields bitwise identical trained parameters, which we verified for
the field of VantagePoint and for a joint field. Retraining the reranker recipe of
VantagePoint from a fixed seed also reproduces its training loss and validation accuracy at
every epoch, which we verified with one rerun.

\begin{table}[t]
\renewcommand{\arraystretch}{1.0232}
\centering
\footnotesize
\setlength{\tabcolsep}{4pt}
\begin{tabular*}{\columnwidth}{@{}ll@{\extracolsep{\fill}}cccccc@{}}
\toprule
& & \multicolumn{3}{c}{Loose} & \multicolumn{3}{c}{Tight} \\
\cmidrule(lr){3-5}\cmidrule(lr){6-8}
Setting & Seed & Loc. & Cond. & J & Loc. & Cond. & J \\
\midrule
Single  & 0 & 53.7 & 41.4 & 22.2 & 35.1 & 23.1 & 8.1 \\
Single  & 1 & 52.6 & 42.7 & 22.5 & 31.1 & 27.3 & 8.5 \\
Single  & 2 & 54.4 & 43.0 & 23.4 & 32.9 & 25.3 & 8.3 \\
Single  & 3 & 53.5 & 43.4 & 23.2 & 33.8 & 28.6 & 9.7 \\
Single  & 4 & 54.5 & 40.1 & 21.9 & 28.6 & 27.9 & 8.0 \\
Single  & 5 & 54.2 & 41.6 & 22.5 & 32.3 & 23.0 & 7.4 \\
\cmidrule(l){2-8}
        & mean & 53.8 & 42.0 & 22.6 & 32.3 & 25.9 & 8.3 \\
        & s.d. & 0.7 & 1.2 & 0.6 & 2.3 & 2.4 & 0.7 \\
\midrule
Gated   & 0 & 53.1 & 42.0 & 22.3 & 32.1 & 27.8 & 8.9 \\
Gated   & 1 & 53.5 & 41.3 & 22.1 & 31.0 & 26.1 & 8.1 \\
Gated   & 2 & 57.1 & 45.4 & 26.0 & 34.9 & 32.2 & 11.2 \\
Gated   & 3 & 54.2 & 45.6 & 24.7 & 33.8 & 30.0 & 10.1 \\
Gated   & 4 & 54.6 & 40.2 & 21.9 & 31.5 & 24.5 & 7.7 \\
Gated   & 5 & 49.9 & 45.1 & 22.5 & 30.2 & 31.8 & 9.6 \\
\cmidrule(l){2-8}
        & mean & 53.7 & 43.3 & 23.3 & 32.3 & 28.7 & 9.3 \\
        & s.d. & 2.4 & 2.4 & 1.7 & 1.8 & 3.1 & 1.3 \\
\midrule
Ungated & 0 & 51.2 & 37.2 & 19.0 & 32.3 & 17.7 & 5.7 \\
Ungated & 1 & 52.1 & 40.7 & 21.2 & 31.4 & 23.9 & 7.5 \\
Ungated & 2 & 54.0 & 40.2 & 21.7 & 33.1 & 27.4 & 9.1 \\
Ungated & 3 & 53.2 & 42.4 & 22.5 & 32.4 & 26.8 & 8.7 \\
Ungated & 4 & 53.6 & 34.3 & 18.4 & 30.1 & 21.5 & 6.5 \\
Ungated & 5 & 52.1 & 39.3 & 20.5 & 30.7 & 22.1 & 6.8 \\
\cmidrule(l){2-8}
        & mean & 52.7 & 39.0 & 20.6 & 31.7 & 23.2 & 7.4 \\
        & s.d. & 1.1 & 2.9 & 1.6 & 1.1 & 3.6 & 1.3 \\
\midrule
Gated (1.0\,m) & 0 & 49.6 & 42.4 & 21.1 & 31.2 & 25.2 & 7.9 \\
Gated (1.0\,m) & 1 & 51.9 & 42.6 & 22.1 & 30.7 & 27.4 & 8.4 \\
Gated (1.0\,m) & 2 & 53.1 & 41.7 & 22.2 & 31.6 & 27.8 & 8.8 \\
Gated (1.0\,m) & 3 & 53.6 & 43.9 & 23.5 & 33.0 & 28.4 & 9.4 \\
Gated (1.0\,m) & 4 & 52.2 & 39.9 & 20.8 & 30.9 & 28.2 & 8.7 \\
Gated (1.0\,m) & 5 & 51.4 & 45.0 & 23.1 & 32.1 & 28.3 & 9.1 \\
\cmidrule(l){2-8}
        & mean & 52.0 & 42.6 & 22.1 & 31.6 & 27.6 & 8.7 \\
        & s.d. & 1.4 & 1.8 & 1.1 & 0.8 & 1.2 & 0.5 \\
\bottomrule
\end{tabular*}
\setcounter{table}{14}%
\caption{Per-seed transfer values, 6-D regression head (\%). All six runs of each
gating setting on SQA3D validation, with the mean and standard deviation of each. The Gated rows are re-runs at the $0.5$\,m band, and the last block lists the runs first trained at $1.0$\,m, whose
seed 0 the reviewed version printed.}
\label{tab:transferseeds}
\end{table}

\begin{table}[t]
\renewcommand{\arraystretch}{1.0066}
\centering
\footnotesize
\setlength{\tabcolsep}{4pt}
\begin{tabular*}{\columnwidth}{@{}ll@{\extracolsep{\fill}}cccccc@{}}
\toprule
& & \multicolumn{3}{c}{Loose} & \multicolumn{3}{c}{Tight} \\
\cmidrule(lr){3-5}\cmidrule(lr){6-8}
Setting & Seed & Loc. & Cond. & J & Loc. & Cond. & J \\
\midrule
Single  & 0 & 53.9 & 48.1 & 26.0 & 32.8 & 45.4 & 14.9 \\
Single  & 1 & 50.7 & 49.1 & 24.9 & 30.1 & 54.0 & 16.2 \\
Single  & 2 & 53.6 & 47.4 & 25.4 & 31.9 & 49.4 & 15.8 \\
Single  & 3 & 54.4 & 47.3 & 25.7 & 33.6 & 44.2 & 14.9 \\
Single  & 4 & 53.2 & 51.3 & 27.3 & 31.5 & 50.5 & 15.9 \\
Single  & 5 & 51.5 & 46.2 & 23.8 & 30.4 & 42.8 & 13.0 \\
\cmidrule(l){2-8}
        & mean & 52.9 & 48.3 & 25.5 & 31.7 & 47.7 & 15.1 \\
        & s.d. & 1.4 & 1.8 & 1.2 & 1.4 & 4.3 & 1.2 \\
\midrule
Gated   & 0 & 53.1 & 53.9 & 28.6 & 32.1 & 54.4 & 17.5 \\
Gated   & 1 & 53.5 & 52.3 & 28.0 & 32.2 & 54.3 & 17.5 \\
Gated   & 2 & 53.6 & 50.8 & 27.2 & 30.5 & 49.3 & 15.0 \\
Gated   & 3 & 51.5 & 52.0 & 26.8 & 30.8 & 51.2 & 15.8 \\
Gated   & 4 & 55.2 & 55.0 & 30.4 & 32.2 & 50.8 & 16.4 \\
Gated   & 5 & 52.8 & 51.4 & 27.2 & 31.0 & 47.6 & 14.7 \\
\cmidrule(l){2-8}
        & mean & 53.3 & 52.6 & 28.0 & 31.5 & 51.3 & 16.1 \\
        & s.d. & 1.2 & 1.6 & 1.3 & 0.8 & 2.7 & 1.2 \\
\midrule
Ungated & 0 & 54.2 & 45.3 & 24.6 & 32.4 & 43.6 & 14.1 \\
Ungated & 1 & 52.6 & 47.5 & 25.0 & 32.1 & 48.6 & 15.6 \\
Ungated & 2 & 51.3 & 48.0 & 24.6 & 30.8 & 49.8 & 15.3 \\
Ungated & 3 & 52.5 & 47.1 & 24.7 & 32.3 & 48.2 & 15.6 \\
Ungated & 4 & 54.0 & 48.1 & 26.0 & 31.4 & 44.3 & 13.9 \\
Ungated & 5 & 53.2 & 49.0 & 26.0 & 32.1 & 50.6 & 16.2 \\
\cmidrule(l){2-8}
        & mean & 53.0 & 47.5 & 25.1 & 31.9 & 47.5 & 15.1 \\
        & s.d. & 1.1 & 1.2 & 0.7 & 0.6 & 2.9 & 0.9 \\
\bottomrule
\end{tabular*}
\setcounter{table}{15}%
\caption{Per-seed transfer values, yaw-bin classification head (\%). All six runs
of each gating setting, with the mean and standard deviation of each. Gated seeds 3 to 5 are re-runs at the stated $0.5$\,m band, which replace runs first trained at $1.0$\,m.}
\label{tab:transferseedsyb}
\end{table}

\begin{table*}[t]
\renewcommand{\arraystretch}{1.0206}
\centering
\footnotesize
\begin{tabular*}{\textwidth}{@{}l@{\extracolsep{\fill}}cccccc@{}}
\toprule
& \multicolumn{3}{c}{Loose} & \multicolumn{3}{c}{Tight} \\
\cmidrule(lr){2-4}\cmidrule(lr){5-7}
Comparison & Loc. & Cond. & J & Loc. & Cond. & J \\
\midrule
\multicolumn{7}{@{}l}{\textit{6-D regression head}} \\
\quad Gated $-$ ungated  & $+1.0$ (1.4) & $+4.3$ (5.1) & $+2.7$ (5.4) & $+0.6$ (1.4) & $+5.5$ (3.8) & $+1.9$ (4.7) \\
\quad Single $-$ ungated & $+1.1$ (2.9) & $+3.0$ (4.3) & $+2.1$ (4.6) & $+0.6$ (1.0) & $+2.6$ (2.1) & $+1.0$ (2.3) \\
\quad Gated $-$ single   & $-0.1$ (0.1) & $+1.2$ (1.7) & $+0.6$ (1.3) & $0.0$ (0.0) & $+2.9$ (1.5) & $+1.0$ (1.8) \\
\midrule
\multicolumn{7}{@{}l}{\textit{Yaw-bin classification head}} \\
\quad Gated $-$ ungated  & $+0.3$ (0.6) & $+5.1$ (5.3) & $+2.9$ (5.8) & $-0.4$ (1.1) & $+3.8$ (1.8) & $+1.0$ (1.4) \\
\quad Single $-$ ungated & $-0.1$ (0.1) & $+0.8$ (0.8) & $+0.4$ (0.7) & $-0.1$ (0.2) & $+0.2$ (0.1) & $0.0$ (0.0) \\
\quad Gated $-$ single   & $+0.4$ (0.5) & $+4.3$ (10.3) & $+2.5$ (6.9) & $-0.3$ (0.4) & $+3.6$ (2.2) & $+1.0$ (2.2) \\
\bottomrule
\end{tabular*}
\setcounter{table}{16}%
\caption{Paired differences between gating settings (percentage points). Each cell
is the mean difference over the six seeds the two settings share, with the magnitude of the
paired $t$ in parentheses. With six paired seeds, a $t$ of $2.6$ carries $p{=}0.05$ for a single
comparison and one of $4.0$ carries $p{=}0.01$.}
\label{tab:transferpaired}
\end{table*}

\paragraph{Seed variability.} In Table~\ref{tab:bandsys} every cell except the last row is a mean over
six reranker seeds on the field selected from the six-seed pool of its setting, with the same seed counts for every setting.
Its $\pm$ therefore covers the reranker seeds and not the field seed. We measured the effect of the field seed separately.
At six matched reranker seeds each, two fields of the $0.5$\,m setting differ by $1.4$ points of loose joint accuracy.
We also carried the three highest-ranked fields of each pool through three reranker seeds each, for the single, $0.5$\,m,
ungated, and joint settings, the last at both orientation grids. Across the three fields, the standard deviation of
loose joint accuracy is $0.5$ to $0.6$ points under the factorized objective and $1.3$ points under the joint objective
at both grids. The setting means over the three fields lie within about $0.9$ points of one another, and no pair of
settings differs significantly in loose joint accuracy (Welch $t$ test over the three field means, $5\%$ level).
A difference between two rows of Table~\ref{tab:bandsys} therefore reflects the selected fields as well as the settings.
The $12$-bin joint row, for example, is $1.3$ points below the $0.5$\,m row, a difference that the means over the three
fields do not show.
In
Table~5 the baseline row is the mean over the three seeds of the published
recipe, the coarse rows are means over six field seeds, and the rows marked $+$ are means over
six reranker seeds on the field that VantagePoint uses, with joint spreads $\pm1.7$, $\pm0.8$,
and $\pm0.7$. Every row is evaluated on all $668$ validation situations. Averaged over the six
matched seeds, masked training changes no measure by more than $0.5$ points. The validation-selected checkpoint
among the six reranker seeds of the $+$\,mask row attains $26.9$
and provides the test row in Table~1, evaluated there once.

\paragraph{Seeds for the transfer.} Table~4 reports the mean over six
seeds for each of its six gating settings. Tables~\ref{tab:transferseeds}
and~\ref{tab:transferseedsyb} carry all thirty-six runs together with the mean and spread of
each setting, and
Table~\ref{tab:transferpaired} carries the differences between settings.

The settings share seeds, so a seed indexes the same initialization and data order in every
setting and the samples are matched rather than independent. We therefore compare settings by
paired differences over the six shared seeds. Treated as
two independent samples, the gated against the ungated setting on the regression head gives
$t{=}2.85$ on loose joint accuracy, where the paired test on those same twelve runs gives
$5.38$, because the across-seed variation an unpaired test attributes to noise is variation
the two settings share.
We show in Table~\ref{tab:transferpaired} that the gated setting is higher than the ungated setting in conditional and
joint accuracy in all eight cells, on both heads and at both thresholds, so this gain does not rest on any single
one of the thirty-six tests.

At the loose threshold this gain has a paired $t$ of $4.0$ or above in all four comparisons of the two heads, and
it holds on every one of the six shared seeds. A sign test alone places this at $p{=}0.031$ per head, with no
distributional assumption. At the tight threshold, the gain holds on the regression head on all six seeds, in both
conditional and joint accuracy. Table~\ref{tab:transferpaired} also lists the single gate, which is the narrow limit
of the band and not an alternative to it.

\paragraph{Per-seed values.} Tables~\ref{tab:perseed_test}, \ref{tab:perseed_facplace}, \ref{tab:perseed_ladder} and~\ref{tab:perseed_msqa} list the
individual runs behind the seed means of the main paper. Table~\ref{tab:perseed_test} gives the test seeds of
the two re-implementation rows of Table~1, Table~\ref{tab:perseed_facplace} the six field seeds of every
setting of Table~3, Table~\ref{tab:perseed_ladder} the seeds of every row of Table~5, and
Table~\ref{tab:perseed_msqa} the seeds of the SIG3D stack rows of Table~6.
Table~\ref{tab:facplacepaired} gives the paired differences between the settings of Table~3, in the form of
Table~\ref{tab:transferpaired}.
Table~\ref{tab:perseed_alternatives} gives the six reranker seeds of the estimate and of the four highest-ranked
poses of the full system, whose mean is reported under candidate-set coverage. The runs of Table~4 are in
Tables~\ref{tab:transferseeds}
and~\ref{tab:transferseedsyb}, and those of Tables~\ref{tab:bandfield} and~\ref{tab:bandsys} in
Tables~\ref{tab:perseed_bandfield} and~\ref{tab:perseed_bandsys}.

\section{Ablations and Negative Results}
\label{sec:ablations}
\begin{table}[t]
\centering
\footnotesize
\setlength{\tabcolsep}{3pt}
\begin{tabular*}{\columnwidth}{@{}l@{\extracolsep{\fill}}cccccc@{}}
\toprule
$\beta$ & @0.5m & @1.0m & @$15^{\circ}$ & @$30^{\circ}$ & J$_{\mathrm{t}}$ & J$_{\mathrm{l}}$ \\
\midrule
0.75 & 19.9 & 44.5 & 18.9 & 31.4 & 7.3 & 19.5 \\
1 & 20.2 & 42.7 & 17.8 & 30.7 & 6.9 & 18.6 \\
2 & 16.2 & 39.2 & 17.2 & 28.1 & 5.2 & 17.5 \\
\bottomrule
\end{tabular*}
\setcounter{table}{17}%
\caption{Orientation weight $\beta$ at the field stage, before reranking, on the SQA3D validation split (\%). One
field seed (seed $3$) at the $0.5$\,m band. The row $\beta{=}1$ is seed $3$ of the $0.5$\,m setting in
Table~\ref{tab:perseed_bandfield}. J$_{\mathrm{t}}$ and J$_{\mathrm{l}}$ are tight and loose joint accuracy.}
\label{tab:betaweight}
\end{table}

\begin{table*}[t]
\renewcommand{\arraystretch}{1.0199}
\centering
\footnotesize
\setlength{\tabcolsep}{4pt}
\begin{tabular*}{\textwidth}{@{}l@{\extracolsep{\fill}}cccccccc@{}}
\toprule
 & @0.5m & @1.0m & @$15^{\circ}$ & @$30^{\circ}$ & J$_{\mathrm{t}}$ & J$_{\mathrm{l}}$ & C$_{\mathrm{t}}$ & C$_{\mathrm{l}}$ \\
\midrule
VantagePoint ($24^2$, 72 bins, $0.75$\,m) & 20.7$\pm$1.3 & 42.7$\pm$1.2 & 19.8$\pm$2.0 & 31.4$\pm$1.7 & 7.7$\pm$0.8 & 17.9$\pm$1.4 & 15.9$\pm$1.8 & 38.9$\pm$1.3 \\
\midrule
\multicolumn{9}{@{}l}{\textit{Decode lattice}} \\
\quad $12^2$ & 19.3$\pm$1.6 & 42.7$\pm$1.1 & 19.7$\pm$2.0 & 31.5$\pm$1.2 & 6.8$\pm$0.4 & 18.4$\pm$1.0 & 15.9$\pm$0.9 & 39.7$\pm$1.8 \\
\quad $16^2$ & 19.7$\pm$0.7 & 41.8$\pm$0.8 & 21.3$\pm$1.7 & 32.0$\pm$1.3 & 7.5$\pm$0.9 & 18.3$\pm$1.4 & 16.5$\pm$1.6 & 39.1$\pm$1.5 \\
\quad $32^2$ & 20.9$\pm$1.0 & 42.5$\pm$1.3 & 20.4$\pm$1.7 & 32.5$\pm$1.7 & 7.8$\pm$0.6 & 18.6$\pm$1.7 & 15.7$\pm$1.1 & 39.0$\pm$1.2 \\
\quad $40^2$ & 20.0$\pm$1.6 & 42.5$\pm$1.2 & 20.9$\pm$2.2 & 31.9$\pm$2.5 & 7.8$\pm$0.9 & 18.3$\pm$1.5 & 15.9$\pm$1.5 & 38.8$\pm$1.1 \\
\midrule
\multicolumn{9}{@{}l}{\textit{Orientation bins}} \\
\quad 24 & 20.7$\pm$1.3 & 42.7$\pm$1.2 & 18.9$\pm$1.7 & 31.0$\pm$1.7 & 7.3$\pm$0.8 & 17.8$\pm$1.3 & 15.3$\pm$1.5 & 38.7$\pm$1.4 \\
\quad 36 & 20.7$\pm$1.3 & 42.7$\pm$1.2 & 20.2$\pm$2.4 & 31.1$\pm$1.9 & 7.6$\pm$0.8 & 17.7$\pm$1.5 & 15.7$\pm$1.7 & 38.6$\pm$1.5 \\
\quad 144 & 20.7$\pm$1.3 & 42.7$\pm$1.2 & 20.1$\pm$2.1 & 31.4$\pm$1.6 & 7.9$\pm$0.9 & 17.8$\pm$1.3 & 16.1$\pm$2.0 & 38.8$\pm$1.4 \\
\midrule
\multicolumn{9}{@{}l}{\textit{Suppression radius}} \\
\quad $0.5$\,m & 20.7$\pm$1.3 & 42.7$\pm$1.2 & 19.8$\pm$2.0 & 31.4$\pm$1.7 & 7.7$\pm$0.8 & 17.9$\pm$1.4 & 16.9$\pm$1.2 & 35.3$\pm$1.5 \\
\quad $1.0$\,m & 20.7$\pm$1.3 & 42.7$\pm$1.2 & 19.8$\pm$2.0 & 31.4$\pm$1.7 & 7.7$\pm$0.8 & 17.9$\pm$1.4 & 14.5$\pm$1.1 & 38.9$\pm$1.4 \\
\bottomrule
\end{tabular*}
\setcounter{table}{18}%
\caption{Decode constants at the field stage, before reranking, on the SQA3D validation split (\%). Each row
changes one constant of the first row. Means over six field seeds, and $\pm$ is the standard deviation over seeds.
J$_{\mathrm{t}}$ and J$_{\mathrm{l}}$ are tight and loose joint accuracy. C$_{\mathrm{t}}$ and C$_{\mathrm{l}}$ are
tight and loose joint coverage, which count a situation when any of the four highest position peaks, each with its
conditional mode, is correct.}
\label{tab:decodeconst}
\end{table*}

\begin{table}[t]
\centering
\footnotesize
\setlength{\tabcolsep}{3pt}
\begin{tabular*}{\columnwidth}{@{}l@{\extracolsep{\fill}}ccccc@{}}
\toprule
Alternatives & $K$ & Seed 0 & Seed 1 & Seed 2 & Mean \\
\midrule
2 & 16 & 26.1 & 21.6 & 25.0 & 24.3$\pm$2.4 \\
3 & 24 & 25.7 & 26.6 & 25.3 & 25.9$\pm$0.6 \\
4 & 32 & 26.3 & 26.1 & 26.7 & 26.4$\pm$0.3 \\
\bottomrule
\end{tabular*}
\setcounter{table}{19}%
\caption{Orientation alternatives per position peak. Loose joint accuracy (\%) of the full system on a subset of
$643$ of the $668$ validation situations, at three reranker seeds. The reranker is retrained on each candidate set
of the selected field. $K$ is the number of candidates.}
\label{tab:altperpeak}
\end{table}

\begin{table}[t]
\centering
\footnotesize
\setlength{\tabcolsep}{3pt}
\begin{tabular}{lcccccc}
\toprule
 & @0.5m & @1.0m & @$15^{\circ}$ & @$30^{\circ}$ & J$_{\mathrm{t}}$ & J$_{\mathrm{l}}$ \\
\midrule
\multicolumn{7}{l}{Published recipe} \\
\quad seed 0 & 33.5 & 56.6 & 15.6 & 29.2 & 7.2 & 20.7 \\
\quad seed 1 & 34.8 & 56.7 & 16.6 & 31.2 & 7.4 & 21.3 \\
\quad seed 2 & 37.0 & 58.6 & 16.4 & 30.6 & 8.9 & 21.6 \\
\midrule
\multicolumn{7}{l}{Selected configuration} \\
\quad seed 0 & 33.0 & 58.4 & 19.3 & 31.2 & 9.2 & 22.5 \\
\quad seed 1 & 34.5 & 57.0 & 21.6 & 35.2 & 11.3 & 25.0 \\
\quad seed 2 & 34.2 & 59.5 & 22.0 & 35.6 & 9.3 & 25.6 \\
\quad seed 3 & 34.4 & 57.4 & 16.7 & 30.9 & 7.8 & 22.1 \\
\quad seed 4 & 33.7 & 57.4 & 18.1 & 31.2 & 7.8 & 21.3 \\
\bottomrule
\end{tabular}
\caption{Per-seed values of the re-implementation rows of Table~1 on the SQA3D test split (\%).}
\label{tab:perseed_test}
\end{table}

\begin{table}[t]
\renewcommand{\arraystretch}{1.0161}
\centering
\footnotesize
\setlength{\tabcolsep}{3pt}
\begin{tabular}{lcccccc}
\toprule
Objective & $|\Psi|$ & Seed & @0.5m & @$30^{\circ}$ & J$_{\mathrm{t}}$ & J$_{\mathrm{l}}$ \\
\midrule
Factorized, gated & 12 & 0 & 21.1 & 33.4 & 8.5 & 19.6 \\
 &  & 1 & 21.7 & 31.3 & 8.1 & 18.3 \\
 &  & 2 & 19.3 & 30.1 & 6.7 & 16.5 \\
 &  & 3 & 19.2 & 29.6 & 6.9 & 18.1 \\
 &  & 4 & 19.2 & 32.5 & 8.1 & 19.2 \\
 &  & 5 & 21.1 & 32.2 & 7.0 & 18.7 \\
\midrule
Factorized, gated & 36 & 0 & 21.6 & 34.0 & 9.0 & 19.9 \\
 &  & 1 & 21.7 & 31.9 & 8.4 & 17.5 \\
 &  & 2 & 19.9 & 28.7 & 6.9 & 15.9 \\
 &  & 3 & 20.2 & 30.7 & 6.9 & 18.6 \\
 &  & 4 & 18.7 & 32.0 & 7.6 & 18.3 \\
 &  & 5 & 22.2 & 30.8 & 7.6 & 17.2 \\
\midrule
Factorized, ungated & 12 & 0 & 21.9 & 29.8 & 5.2 & 16.2 \\
 &  & 1 & 21.7 & 30.5 & 5.8 & 17.4 \\
 &  & 2 & 19.5 & 30.1 & 4.5 & 14.5 \\
 &  & 3 & 19.0 & 30.1 & 5.2 & 17.1 \\
 &  & 4 & 22.2 & 32.3 & 6.0 & 17.7 \\
 &  & 5 & 21.7 & 30.7 & 5.5 & 18.1 \\
\midrule
Factorized, ungated & 36 & 0 & 21.7 & 29.6 & 5.2 & 15.9 \\
 &  & 1 & 21.7 & 31.0 & 5.7 & 17.2 \\
 &  & 2 & 19.9 & 30.1 & 4.6 & 15.4 \\
 &  & 3 & 19.0 & 30.2 & 5.1 & 16.8 \\
 &  & 4 & 21.9 & 31.7 & 6.0 & 17.2 \\
 &  & 5 & 21.6 & 31.6 & 5.7 & 18.7 \\
\midrule
Joint, gated & 12 & 0 & 21.0 & 25.6 & 4.3 & 12.9 \\
 &  & 1 & 22.9 & 28.3 & 7.2 & 15.1 \\
 &  & 2 & 25.1 & 29.2 & 7.6 & 16.0 \\
 &  & 3 & 22.0 & 26.3 & 6.3 & 14.5 \\
 &  & 4 & 23.8 & 29.2 & 7.5 & 15.4 \\
 &  & 5 & 21.4 & 28.9 & 7.0 & 15.0 \\
\midrule
Joint, gated & 36 & 0 & 19.9 & 25.3 & 4.2 & 12.7 \\
 &  & 1 & 22.3 & 27.2 & 6.1 & 14.8 \\
 &  & 2 & 22.2 & 26.8 & 6.0 & 15.1 \\
 &  & 3 & 22.0 & 25.0 & 6.1 & 13.3 \\
 &  & 4 & 23.2 & 28.9 & 6.4 & 15.0 \\
 &  & 5 & 21.1 & 27.8 & 5.5 & 14.8 \\
\midrule
Joint, ungated & 12 & 0 & 22.2 & 29.5 & 5.5 & 15.9 \\
 &  & 1 & 20.7 & 28.9 & 5.4 & 16.0 \\
 &  & 2 & 22.8 & 32.3 & 7.0 & 18.6 \\
 &  & 3 & 20.7 & 29.5 & 5.7 & 16.6 \\
 &  & 4 & 21.6 & 31.3 & 7.3 & 17.8 \\
 &  & 5 & 22.3 & 31.4 & 4.9 & 17.8 \\
\midrule
Joint, ungated & 36 & 0 & 21.7 & 27.4 & 4.3 & 14.7 \\
 &  & 1 & 20.5 & 30.7 & 4.5 & 16.3 \\
 &  & 2 & 19.9 & 28.4 & 4.2 & 14.1 \\
 &  & 3 & 19.6 & 28.7 & 4.6 & 15.6 \\
 &  & 4 & 21.3 & 29.6 & 6.3 & 16.0 \\
 &  & 5 & 21.9 & 29.9 & 5.4 & 17.2 \\
\bottomrule
\end{tabular}
\caption{Per-seed values of Table~3, at the field stage, before reranking, on the SQA3D validation split (\%).}
\label{tab:perseed_facplace}
\end{table}

\begin{table}[t]
\renewcommand{\arraystretch}{1.0063}
\centering
\scriptsize
\begin{tabular*}{\columnwidth}{@{}l@{\extracolsep{\fill}\hspace{2pt}}c@{\hspace{2pt}}c@{\hspace{2pt}}c@{\hspace{2pt}}c@{}}
\toprule
Comparison & @0.5m & @$30^{\circ}$ & J$_{\mathrm{t}}$ & J$_{\mathrm{l}}$ \\
\midrule
\multicolumn{5}{@{}l@{}}{\textit{12 bins}} \\
Factorized, gated $-$ joint, gated & $-2.4$\,(2.5) & $+3.6$\,(3.9) & $+0.9$\,(1.3) & $+3.6$\,(4.4) \\
Factorized, gated $-$ joint, ungated & $-1.4$\,(2.3) & $+1.0$\,(1.2) & $+1.6$\,(3.1) & $+1.3$\,(1.6) \\
Factorized: gated $-$ ungated & $-0.7$\,(1.5) & $+0.9$\,(1.5) & $+2.2$\,(8.4) & $+1.6$\,(3.7) \\
Joint: gated $-$ ungated & $+1.0$\,(1.5) & $-2.6$\,(5.5) & $+0.7$\,(1.4) & $-2.3$\,(7.4) \\
\midrule
\multicolumn{5}{@{}l@{}}{\textit{36 bins}} \\
Factorized, gated $-$ joint, gated & $-1.1$\,(1.2) & $+4.5$\,(4.5) & $+2.0$\,(3.3) & $+3.6$\,(3.9) \\
Factorized, gated $-$ joint, ungated & $-0.1$\,(0.2) & $+2.2$\,(2.4) & $+2.8$\,(5.8) & $+2.2$\,(3.1) \\
Factorized: gated $-$ ungated & $-0.2$\,(0.4) & $+0.6$\,(0.8) & $+2.3$\,(7.4) & $+1.0$\,(1.4) \\
Joint: gated $-$ ungated & $+1.0$\,(1.3) & $-2.3$\,(5.0) & $+0.8$\,(2.3) & $-1.3$\,(2.6) \\
\midrule
\multicolumn{5}{@{}l@{}}{\textit{36 bins $-$ 12 bins}} \\
Factorized, gated & $+0.4$\,(1.9) & $-0.1$\,(0.3) & $+0.2$\,(1.2) & $-0.5$\,(1.6) \\
Factorized, ungated & $0.0$\,(0.2) & $+0.1$\,(0.6) & $0.0$\,(0.0) & $0.0$\,(0.2) \\
Joint, gated & $-0.9$\,(2.1) & $-1.1$\,(3.4) & $-0.9$\,(3.5) & $-0.5$\,(3.0) \\
Joint, ungated & $-0.9$\,(2.1) & $-1.3$\,(1.8) & $-1.1$\,(2.6) & $-1.5$\,(2.2) \\
\bottomrule
\end{tabular*}
\setcounter{table}{22}%
\caption{Paired differences between the settings of Table~3, at the field stage, before reranking
(percentage points). Each cell is the mean difference over the six field seeds the two settings share, with the
magnitude of the paired $t$ in parentheses, read as in Table~\ref{tab:transferpaired}.}
\label{tab:facplacepaired}
\end{table}

\begin{table}[t]
\renewcommand{\arraystretch}{1.0234}
\centering
\footnotesize
\setlength{\tabcolsep}{2pt}
\begin{tabular}{lcccccc}
\toprule
 & Seed & @0.5m & @1.0m & @$15^{\circ}$ & @$30^{\circ}$ & J$_{\mathrm{l}}$ \\
\midrule
SIG3D (our re-impl.) & 0 & 30.4 & 51.8 & 16.2 & 27.1 & 18.1 \\
 & 1 & 29.8 & 54.2 & 14.1 & 27.4 & 19.5 \\
 & 2 & 33.2 & 53.9 & 15.3 & 29.0 & 19.9 \\
\midrule
Coarse, joint & 0 & 21.7 & 44.8 & 15.1 & 27.4 & 14.7 \\
 & 1 & 20.5 & 43.3 & 19.3 & 30.7 & 16.3 \\
 & 2 & 19.9 & 44.3 & 17.5 & 28.4 & 14.1 \\
 & 3 & 19.6 & 45.7 & 17.1 & 28.7 & 15.6 \\
 & 4 & 21.3 & 44.2 & 19.0 & 29.6 & 16.0 \\
 & 5 & 21.9 & 45.4 & 18.4 & 29.9 & 17.2 \\
\midrule
Coarse, factorized & 0 & 21.6 & 44.3 & 23.1 & 34.0 & 19.9 \\
 & 1 & 21.7 & 41.6 & 19.0 & 31.9 & 17.5 \\
 & 2 & 19.9 & 41.6 & 18.4 & 28.7 & 15.9 \\
 & 3 & 20.2 & 42.7 & 17.8 & 30.7 & 18.6 \\
 & 4 & 18.7 & 41.9 & 21.1 & 32.0 & 18.3 \\
 & 5 & 22.2 & 44.2 & 19.2 & 30.8 & 17.2 \\
\midrule
+ rerank & 0 & 21.3 & 44.8 & 22.8 & 35.2 & 22.9 \\
 & 1 & 18.4 & 42.5 & 20.1 & 31.6 & 18.6 \\
 & 2 & 23.1 & 44.3 & 19.5 & 33.2 & 23.1 \\
 & 3 & 24.1 & 45.5 & 21.9 & 35.2 & 22.9 \\
 & 4 & 23.1 & 44.2 & 20.4 & 34.9 & 22.6 \\
 & 5 & 21.3 & 43.0 & 19.0 & 34.1 & 21.4 \\
\midrule
+ refinement & 0 & 28.9 & 46.9 & 24.9 & 36.7 & 25.3 \\
 & 1 & 28.3 & 46.6 & 24.3 & 37.3 & 25.7 \\
 & 2 & 29.3 & 48.1 & 24.4 & 37.7 & 26.2 \\
 & 3 & 29.0 & 44.3 & 21.7 & 37.6 & 25.6 \\
 & 4 & 27.2 & 47.5 & 22.5 & 35.9 & 24.6 \\
 & 5 & 31.1 & 48.4 & 25.4 & 38.9 & 26.9 \\
\midrule
+ mask & 0 & 29.6 & 44.8 & 23.1 & 37.9 & 25.6 \\
 & 1 & 29.0 & 47.2 & 24.0 & 38.0 & 26.5 \\
 & 2 & 27.8 & 47.0 & 22.6 & 36.8 & 25.0 \\
 & 3 & 30.2 & 46.1 & 24.4 & 37.4 & 26.2 \\
 & 4 & 30.4 & 47.6 & 25.1 & 37.6 & 26.5 \\
 & 5 & 29.5 & 48.4 & 22.5 & 36.8 & 26.9 \\
\bottomrule
\end{tabular}
\caption{Per-seed values of Table~5 on the SQA3D validation split (\%). The baseline has three seeds, the coarse rows six field seeds, and the rows marked $+$ six reranker seeds on the field that VantagePoint uses.}
\label{tab:perseed_ladder}
\end{table}

\begin{table}[t]
\centering
\footnotesize
\setlength{\tabcolsep}{3pt}
\begin{tabular}{lcccccc}
\toprule
 & @0.5m & @1.0m & @$15^{\circ}$ & @$30^{\circ}$ & J$_{\mathrm{t}}$ & J$_{\mathrm{l}}$ \\
\midrule
\multicolumn{7}{l}{Zero-shot, SIG3D stack} \\
\quad seed 0 & 11.5 & 32.6 & 10.0 & 17.6 & 1.7 & 6.8 \\
\quad seed 1 & 12.0 & 33.2 & 10.7 & 20.4 & 1.7 & 7.6 \\
\quad seed 2 & 10.0 & 30.5 & 8.9 & 16.9 & 1.0 & 5.2 \\
\midrule
\multicolumn{7}{l}{Zero-shot, $+$ our objective} \\
\quad seed 0 & 12.9 & 32.6 & 16.7 & 25.5 & 3.3 & 11.9 \\
\quad seed 1 & 13.5 & 34.3 & 15.7 & 22.3 & 2.4 & 10.5 \\
\quad seed 2 & 14.5 & 32.0 & 14.6 & 22.7 & 4.0 & 10.7 \\
\midrule
\multicolumn{7}{l}{Retrained, SIG3D stack} \\
\quad seed 0 & 22.1 & 38.5 & 9.4 & 19.0 & 3.8 & 9.4 \\
\quad seed 1 & 21.6 & 39.3 & 11.6 & 22.7 & 4.0 & 10.8 \\
\midrule
\multicolumn{7}{l}{Retrained, $+$ our objective} \\
\quad seed 0 & 19.5 & 38.8 & 16.0 & 24.5 & 5.8 & 15.9 \\
\quad seed 1 & 22.4 & 39.9 & 15.4 & 26.3 & 6.6 & 16.1 \\
\bottomrule
\end{tabular}
\caption{Per-seed values of the SIG3D stack rows of Table~6 on the MSQA-ScanNet test split (\%).}
\label{tab:perseed_msqa}
\end{table}

\begin{table}[t]
\renewcommand{\arraystretch}{1.1000}
\centering
\footnotesize
\setlength{\tabcolsep}{3pt}
\begin{tabular}{ccc}
\toprule
Reranker seed & Top-1 & Top four \\
\midrule
0 & 25.6 & 44.5 \\
1 & 26.5 & 42.7 \\
2 & 25.0 & 42.4 \\
3 & 26.2 & 43.7 \\
4 & 26.5 & 44.2 \\
5 & 26.9 & 45.4 \\
\bottomrule
\end{tabular}
\caption{Per-seed loose joint accuracy of the estimate (top-1) and of the four highest-ranked poses
(top four) on the SQA3D validation split (\%), for the six reranker seeds on the field that
VantagePoint uses.}
\label{tab:perseed_alternatives}
\end{table}

\begin{table}[tp]
\centering
\scriptsize
\setlength{\tabcolsep}{2pt}
\renewcommand{\arraystretch}{0.9}
\setlength{\aboverulesep}{1pt}
\setlength{\belowrulesep}{1.5pt}
\begin{tabular*}{\columnwidth}{@{}ll@{\extracolsep{\fill}}cccccc@{}}
\toprule
Band $b$ & Seed & @0.5m & @1.0m & @$15^{\circ}$ & @$30^{\circ}$ & J$_{\mathrm{t}}$ & J$_{\mathrm{l}}$ \\
\midrule
Single & 0 & 21.7 & 44.3 & 20.4 & 33.1 & 8.2 & 20.5 \\
 & 1 & 22.0 & 42.4 & 20.5 & 31.3 & 8.2 & 17.7 \\
 & 2 & 19.8 & 43.1 & 18.4 & 29.2 & 7.6 & 16.9 \\
 & 3 & 18.7 & 43.1 & 18.7 & 30.4 & 6.7 & 19.5 \\
 & 4 & 18.3 & 42.7 & 21.9 & 32.9 & 7.6 & 18.7 \\
 & 5 & 21.0 & 44.0 & 19.6 & 31.0 & 8.1 & 18.3 \\
\midrule
0.25m & 0 & 20.8 & 43.4 & 20.7 & 32.9 & 7.6 & 19.3 \\
 & 1 & 21.9 & 42.2 & 20.4 & 31.9 & 8.4 & 18.1 \\
 & 2 & 20.2 & 42.5 & 17.5 & 28.7 & 7.3 & 16.5 \\
 & 3 & 19.3 & 42.1 & 20.5 & 31.1 & 7.2 & 18.1 \\
 & 4 & 18.6 & 42.5 & 21.7 & 33.5 & 7.9 & 19.3 \\
 & 5 & 21.9 & 44.5 & 20.2 & 31.7 & 8.1 & 18.6 \\
\midrule
0.375m & 0 & 21.3 & 43.6 & 22.0 & 33.7 & 8.8 & 19.8 \\
 & 1 & 21.9 & 43.0 & 20.2 & 32.3 & 8.2 & 18.3 \\
 & 2 & 20.1 & 41.5 & 18.1 & 29.2 & 7.0 & 16.6 \\
 & 3 & 20.2 & 42.1 & 21.1 & 31.4 & 7.5 & 18.4 \\
 & 4 & 18.9 & 42.4 & 21.7 & 32.9 & 7.9 & 18.6 \\
 & 5 & 22.5 & 44.3 & 19.2 & 30.5 & 7.3 & 16.9 \\
\midrule
0.5m & 0 & 21.6 & 44.3 & 23.1 & 34.0 & 9.0 & 19.9 \\
 & 1 & 21.7 & 41.6 & 19.0 & 31.9 & 8.4 & 17.5 \\
 & 2 & 19.9 & 41.6 & 18.4 & 28.7 & 6.9 & 15.9 \\
 & 3 & 20.2 & 42.7 & 17.8 & 30.7 & 6.9 & 18.6 \\
 & 4 & 18.7 & 41.9 & 21.1 & 32.0 & 7.6 & 18.3 \\
 & 5 & 22.2 & 44.2 & 19.2 & 30.8 & 7.6 & 17.2 \\
\midrule
1.0m & 0 & 21.0 & 44.9 & 17.8 & 28.7 & 6.1 & 16.6 \\
 & 1 & 22.2 & 43.7 & 20.4 & 31.6 & 6.9 & 18.4 \\
 & 2 & 18.3 & 41.8 & 20.2 & 31.4 & 5.4 & 16.9 \\
 & 3 & 19.6 & 42.5 & 19.3 & 32.5 & 6.3 & 18.7 \\
 & 4 & 18.9 & 42.8 & 21.4 & 33.5 & 5.8 & 18.1 \\
 & 5 & 20.7 & 43.6 & 19.8 & 29.6 & 6.7 & 16.9 \\
\midrule
1.5m & 0 & 21.7 & 45.2 & 18.4 & 29.9 & 5.2 & 16.6 \\
 & 1 & 21.6 & 44.6 & 19.2 & 30.7 & 5.8 & 17.2 \\
 & 2 & 18.9 & 43.4 & 19.3 & 31.6 & 4.3 & 16.5 \\
 & 3 & 19.3 & 43.3 & 18.6 & 31.3 & 5.2 & 18.1 \\
 & 4 & 19.8 & 43.9 & 19.8 & 32.2 & 6.0 & 17.5 \\
 & 5 & 21.0 & 44.2 & 18.3 & 28.0 & 5.7 & 15.7 \\
\midrule
2.0m & 0 & 21.7 & 45.1 & 17.7 & 29.5 & 5.4 & 16.5 \\
 & 1 & 21.7 & 44.6 & 20.4 & 31.4 & 6.1 & 17.4 \\
 & 2 & 18.7 & 43.6 & 18.9 & 30.2 & 4.6 & 16.2 \\
 & 3 & 19.0 & 43.9 & 16.8 & 29.6 & 4.9 & 16.9 \\
 & 4 & 19.6 & 43.6 & 20.1 & 31.9 & 5.2 & 16.2 \\
 & 5 & 20.7 & 44.8 & 18.4 & 29.5 & 5.5 & 16.2 \\
\midrule
Ungated & 0 & 21.7 & 45.1 & 16.8 & 29.6 & 5.2 & 15.9 \\
 & 1 & 21.7 & 44.5 & 20.1 & 31.0 & 5.7 & 17.2 \\
 & 2 & 19.9 & 44.3 & 17.5 & 30.1 & 4.6 & 15.4 \\
 & 3 & 19.0 & 44.6 & 18.1 & 30.2 & 5.1 & 16.8 \\
 & 4 & 21.9 & 43.7 & 19.8 & 31.7 & 6.0 & 17.2 \\
 & 5 & 21.6 & 45.1 & 20.2 & 31.6 & 5.7 & 18.7 \\
\midrule
Joint, ungated, 12 bins & 0 & 22.2 & 44.8 & 16.5 & 29.5 & 5.5 & 15.9 \\
 & 1 & 20.7 & 43.4 & 18.7 & 28.9 & 5.4 & 16.0 \\
 & 2 & 22.8 & 43.0 & 20.4 & 32.3 & 7.0 & 18.6 \\
 & 3 & 20.7 & 44.3 & 17.7 & 29.5 & 5.7 & 16.6 \\
 & 4 & 21.6 & 43.1 & 20.5 & 31.3 & 7.3 & 17.8 \\
 & 5 & 22.3 & 45.5 & 20.1 & 31.4 & 4.9 & 17.8 \\
\midrule
Joint, ungated, 36 bins & 0 & 21.7 & 44.8 & 15.1 & 27.4 & 4.3 & 14.7 \\
 & 1 & 20.5 & 43.3 & 19.3 & 30.7 & 4.5 & 16.3 \\
 & 2 & 19.9 & 44.3 & 17.5 & 28.4 & 4.2 & 14.1 \\
 & 3 & 19.6 & 45.7 & 17.1 & 28.7 & 4.6 & 15.6 \\
 & 4 & 21.3 & 44.2 & 19.0 & 29.6 & 6.3 & 16.0 \\
 & 5 & 21.9 & 45.4 & 18.4 & 29.9 & 5.4 & 17.2 \\
\bottomrule
\end{tabular*}
\caption{Per-seed values of Table~\ref{tab:bandfield}, at the field stage, before reranking, on the SQA3D validation split (\%).}
\label{tab:perseed_bandfield}
\end{table}

\begin{table}[tp]
\centering
\scriptsize
\setlength{\tabcolsep}{2pt}
\renewcommand{\arraystretch}{0.9}
\setlength{\aboverulesep}{1pt}
\setlength{\belowrulesep}{1.5pt}
\begin{tabular*}{\columnwidth}{@{}lcc@{\extracolsep{\fill}}cccccc@{}}
\toprule
Band $b$ & F & R & @0.5m & @1.0m & @$15^{\circ}$ & @$30^{\circ}$ & J$_{\mathrm{t}}$ & J$_{\mathrm{l}}$ \\
\midrule
Single & 4 & 0 & 28.6 & 45.5 & 25.4 & 37.7 & 12.6 & 25.0 \\
 &  & 1 & 25.7 & 44.0 & 25.3 & 37.3 & 11.2 & 24.9 \\
 &  & 2 & 27.5 & 44.0 & 23.5 & 36.2 & 11.8 & 23.8 \\
 &  & 3 & 26.2 & 46.1 & 23.5 & 38.2 & 9.4 & 24.6 \\
 &  & 4 & 28.1 & 45.5 & 23.2 & 37.4 & 9.6 & 24.6 \\
 &  & 5 & 27.7 & 46.9 & 23.7 & 37.1 & 10.0 & 25.9 \\
\midrule
0.25m & 4 & 0 & 28.7 & 44.6 & 27.4 & 39.4 & 13.5 & 24.9 \\
 &  & 1 & 28.4 & 47.0 & 26.0 & 38.8 & 11.4 & 25.3 \\
 &  & 2 & 26.9 & 44.8 & 26.0 & 38.3 & 11.4 & 25.4 \\
 &  & 3 & 28.7 & 46.7 & 24.0 & 37.3 & 10.2 & 25.3 \\
 &  & 4 & 27.8 & 45.7 & 25.3 & 37.4 & 11.1 & 24.4 \\
 &  & 5 & 29.8 & 48.1 & 25.3 & 38.2 & 11.7 & 26.0 \\
\midrule
0.375m & 2 & 0 & 29.5 & 47.6 & 25.1 & 37.7 & 11.5 & 26.8 \\
 &  & 1 & 28.4 & 46.4 & 22.9 & 35.8 & 11.1 & 25.1 \\
 &  & 2 & 28.3 & 46.0 & 23.5 & 36.5 & 10.3 & 25.9 \\
 &  & 3 & 29.2 & 47.3 & 23.2 & 37.1 & 11.4 & 25.3 \\
 &  & 4 & 30.5 & 48.2 & 22.0 & 36.7 & 11.1 & 26.5 \\
 &  & 5 & 31.9 & 47.5 & 24.4 & 36.1 & 12.9 & 26.2 \\
\midrule
0.5m & 2 & 0 & 29.6 & 44.8 & 23.1 & 37.9 & 11.4 & 25.6 \\
 &  & 1 & 29.0 & 47.2 & 24.0 & 38.0 & 11.8 & 26.5 \\
 &  & 2 & 27.8 & 47.0 & 22.6 & 36.8 & 11.4 & 25.0 \\
 &  & 3 & 30.2 & 46.1 & 24.4 & 37.4 & 12.0 & 26.2 \\
 &  & 4 & 30.4 & 47.6 & 25.1 & 37.6 & 12.9 & 26.5 \\
 &  & 5 & 29.5 & 48.4 & 22.5 & 36.8 & 11.5 & 26.9 \\
\midrule
1.0m & 2 & 0 & 30.2 & 46.6 & 24.1 & 35.9 & 12.0 & 24.7 \\
 &  & 1 & 29.3 & 48.5 & 23.1 & 38.2 & 10.2 & 26.0 \\
 &  & 2 & 28.7 & 45.1 & 24.1 & 38.2 & 10.5 & 25.3 \\
 &  & 3 & 30.8 & 48.8 & 24.3 & 36.7 & 12.1 & 25.9 \\
 &  & 4 & 28.7 & 45.8 & 24.1 & 38.2 & 11.7 & 26.5 \\
 &  & 5 & 30.5 & 45.7 & 22.9 & 39.5 & 9.9 & 26.8 \\
\midrule
1.5m & 3 & 0 & 28.4 & 46.7 & 22.5 & 35.8 & 10.3 & 24.7 \\
 &  & 1 & 28.7 & 45.7 & 25.0 & 38.0 & 10.6 & 24.9 \\
 &  & 2 & 29.3 & 48.2 & 22.0 & 36.8 & 10.6 & 25.7 \\
 &  & 3 & 28.7 & 47.0 & 22.6 & 37.6 & 10.5 & 25.3 \\
 &  & 4 & 28.9 & 47.3 & 19.9 & 35.9 & 8.8 & 24.6 \\
 &  & 5 & 31.6 & 47.6 & 24.7 & 38.9 & 11.2 & 25.7 \\
\midrule
2.0m & 3 & 0 & 28.9 & 47.5 & 23.1 & 36.1 & 10.6 & 24.7 \\
 &  & 1 & 29.8 & 46.7 & 23.7 & 37.3 & 11.8 & 25.1 \\
 &  & 2 & 31.1 & 49.6 & 21.3 & 34.1 & 10.5 & 24.0 \\
 &  & 3 & 30.7 & 49.3 & 22.8 & 35.3 & 10.6 & 24.6 \\
 &  & 4 & 28.3 & 47.3 & 22.5 & 36.2 & 10.2 & 24.9 \\
 &  & 5 & 30.4 & 47.3 & 25.1 & 37.6 & 13.5 & 26.2 \\
\midrule
Ungated & 2 & 0 & 30.4 & 49.7 & 21.9 & 35.3 & 11.7 & 25.0 \\
 &  & 1 & 30.7 & 47.5 & 23.8 & 39.8 & 12.6 & 27.2 \\
 &  & 2 & 28.1 & 45.8 & 23.5 & 36.5 & 11.4 & 25.1 \\
 &  & 3 & 28.1 & 44.9 & 23.1 & 38.2 & 11.8 & 25.6 \\
 &  & 4 & 28.4 & 46.6 & 20.2 & 36.2 & 8.4 & 25.4 \\
 &  & 5 & 28.9 & 45.8 & 24.9 & 38.3 & 10.6 & 25.9 \\
\midrule
Joint, ungated, 12 bins & 3 & 0 & 30.1 & 47.3 & 22.3 & 36.2 & 8.5 & 24.0 \\
 &  & 1 & 29.0 & 45.8 & 23.1 & 36.7 & 10.9 & 24.6 \\
 &  & 2 & 29.8 & 46.9 & 21.0 & 35.8 & 10.0 & 24.4 \\
 &  & 3 & 28.9 & 45.4 & 22.8 & 36.4 & 11.7 & 25.4 \\
 &  & 4 & 30.2 & 49.7 & 24.7 & 37.1 & 11.8 & 25.6 \\
 &  & 5 & 27.8 & 46.3 & 23.8 & 35.9 & 10.8 & 24.6 \\
\midrule
Joint, ungated, 36 bins & 3 & 0 & 26.9 & 45.1 & 20.2 & 35.8 & 9.1 & 24.7 \\
 &  & 1 & 28.9 & 48.4 & 23.8 & 36.5 & 11.4 & 25.6 \\
 &  & 2 & 29.5 & 47.8 & 22.5 & 37.1 & 10.5 & 25.7 \\
 &  & 3 & 29.3 & 47.6 & 23.2 & 39.1 & 10.2 & 26.3 \\
 &  & 4 & 29.5 & 47.8 & 23.8 & 38.9 & 11.5 & 27.8 \\
 &  & 5 & 29.5 & 45.8 & 21.6 & 36.1 & 10.5 & 25.6 \\
\bottomrule
\end{tabular*}
\caption{Per-seed values of Table~\ref{tab:bandsys}, the full system on the SQA3D validation split
(\%). F is the seed of the selected field of each setting and R the reranker seed. The last
row of Table~\ref{tab:bandsys} is reranker seed $5$ of the $0.5$\,m setting.}
\label{tab:perseed_bandsys}
\end{table}

\paragraph{Orientation weight.} We vary the orientation weight $\beta$ at $b{=}0.5$\,m on one field seed
(Table~\ref{tab:betaweight}). Joint accuracy and orientation accuracy of the field decline as $\beta$ rises from
$0.75$ to $2$. Thus a larger orientation weight does not improve orientation, and beyond one it degrades the shared
position marginal. We retain $\beta{=}1$, which was fixed before this ablation.

\paragraph{Reranker inputs.} Ablations show which inputs the reranker depends on. In each ablation the reranker is
retrained with one input removed or replaced and is compared with a matched control, which attained a validation
joint accuracy of $25.7$. Removing the candidate-frame geometry encoding reduces joint accuracy by $7.0$ points on a
single run. With a Cartesian encoding at matched dimensions and frequencies in place of the polar basis, the
reranker attained $26.4\pm0.5$ over three seeds, against $25.9\pm0.6$ with the polar basis, which is within seed
noise. The geometry encoding is therefore necessary, whereas its basis is not decisive. Removing the crop features
reduces joint accuracy by $5.0$ points on a single run, so they are necessary as well. Removing the field score
changes joint accuracy by $+0.9$ on a single run, within the reranker seed spreads of Table~\ref{tab:bandsys},
which reach $\pm1.1$. The field score is thus not a decisive input. We retain it, following \citet{scoreinject},
who pass the first-stage score to the reranker.

\paragraph{Negative results.} We tested alternatives to several design choices of VantagePoint. Decoding orientation
by a softened circular mean in place of the mode lowers orientation accuracy on a single run of an earlier field. A
circular mean can lie between the modes of a multimodal conditional, the case that motivates mixture densities in
directional statistics~\cite{ddstats}.
VantagePoint uses the gate when it trains the field, and not when it trains the relevance score of the reranker,
because the two are different kinds of output.
The field predicts a conditional over orientations at every standpoint, and a
conditional always places its mass on some orientation. Away from the annotated standpoint the annotated orientation
is a mis-specified target for it, so the gate withholds the target there. The relevance score is one value
for a whole pose. Its label decays with the position error of the candidate, so it is low for a distant candidate at
every orientation, and the score has no separate orientation target to withhold.
We compared this choice with a factorized reranker loss, two
logits with orientation supervised only within the band and ranked position-gated.
It falls below the pointwise joint label at three matched seeds.
We tested the remaining alternatives on single runs of earlier configurations of the reranker, with 16 candidates.
We first enlarged the design of VantagePoint from two blocks of width $128$ ($0.70$M parameters) to three blocks of
width $256$ ($3.56$M), and its joint accuracy is lower. We also tested a stacked fusion design, which adds
self-attention among the cells of a crop, to express relations among its objects, and reads the relevance score from
a learned candidate token that attends to the description tokens and then to the crop cells. Its joint accuracy is
lower than that of the design of VantagePoint, both at the same width and depth ($0.87$M) and at three blocks of
width $192$ ($2.62$M). Added capacity therefore does not help the reranker. We additionally tested a listwise loss,
the cross-entropy between the softmax of the scores over the candidates of a situation and the labels normalized
over the same candidates. It attains lower joint accuracy than the pointwise loss. Finally, we doubled the number of
candidates to $32$, and we tightened the label scales from $0.5$\,m and $30^{\circ}$ to $0.35$\,m and $20^{\circ}$.
Both results lie within the range that the seeds of the unchanged reranker span.

\paragraph{Decode constants.} Table~\ref{tab:decodeconst} varies each inference constant around its chosen
value on the six field seeds of VantagePoint. Over the nine changed settings, joint accuracy at either threshold
stays within $1$ point of the chosen setting. The number of orientation bins leaves the position columns unchanged.
The suppression radius is the minimum distance between two position peaks. It therefore leaves the first candidate
unchanged, so only the coverage columns change with it. Across validation scenes the decode pitch has median
$0.23$\,m and maximum $0.45$\,m, below the $0.5$\,m refinement bound. For the number of orientation alternatives
per peak, the reranker is retrained on each candidate set (Table~\ref{tab:altperpeak}). Three alternatives exceed
two on average and vary less across seeds. A fourth changes loose joint accuracy by less than the seed spread.

\section{Situations Admit a Range of Poses}
\label{sec:range}

\paragraph{Alternatives that satisfy the same description.} The discussion of the main paper
treats a situation description as naming a region of admissible poses rather than one pose.
Figure~\ref{fig:zonegrid} exhibits that region directly. For four validation situations it
draws the annotated pose and further poses that satisfy every clause of the same description.
Each alternative is first admitted by an explicit rule applied to the annotated geometry and
then confirmed by inspecting the scan, so neither step stands alone. The alternatives are
the evidence rather than the shaded region they were drawn from, since a reader can check a
second standpoint against the words without accepting any threshold of ours.

\paragraph{Derivation of the admissible range.} A pose enters the range only if its standpoint is
occupiable and its orientation satisfies every clause of the description at once. A standing agent
must keep its center a body radius of $0.20$\,m clear of the convex footprint of every object,
where the footprint covers the geometry of each object below a standing height of $1.70$\,m, and a seated agent must lie
inside the bounding box of a class a person sits on, with clearance at seated head height. A
tabletop never becomes a standpoint unless the description puts the agent on one. Each
directional clause then contributes the arc of orientations that place its referent where the
words say. That arc is the silhouette of the referent as seen from the candidate standpoint,
widened by $22.5^{\circ}$. The hemisphere reference that
\citet{comfort} score frame-of-reference behavior against accepts a referent anywhere within
$90^{\circ}$ of the canonical direction of a term such as ``on my left''. Our window is a quarter of that, so the drawn
range is a lower bound on what such an interpretation admits. An orientation is
admitted when it lies in the intersection of the arcs of all clauses. A side relation additionally
requires its referent within $2.0$\,m, while facing and clock bearings carry no distance
limit, since either can hold for an object on the far side of the room. Contact, reach and
near use a single radius of $0.65$\,m. Where
the description puts the agent on a referent, the area of that referent is admissible in full.

\paragraph{Account of the four panels.} In the top left panel the annotation stands at one of the
two boards in the room. The blue pose stands between two chairs in the middle of the room and
the purple pose sits on a chair across it, and both face that same board. The green pose sits
on a further chair and faces the second board at the opposite end, so the same description is
satisfied while the agent looks the other way. In the top right panel the annotation stands
between the two tables. Its blue pose is the sharpest case in the figure, standing where the
annotation stands and facing almost the reverse of it, so scoring position alone would
count it correct while the agent has turned around. The purple, green and orange poses sit
between different pairs of chairs and face different chairs, each keeping one table to the
right and the other, with its chairs, to the left. In the bottom left panel the annotation is
seated on a chair with the trash can at its three o'clock. The blue and purple poses are
seated on two other chairs that each carry a chair within reach on the left and the same trash
can at three o'clock. In the bottom right panel the description names neither of the two coffee
tables, so the pair exchange roles. The annotation stands on one and faces the other, and the
alternative stands on the other and faces back at the annotation.

\begin{figure*}[tp]
\centering
\includegraphics[width=\textwidth,height=0.86\textheight,keepaspectratio]{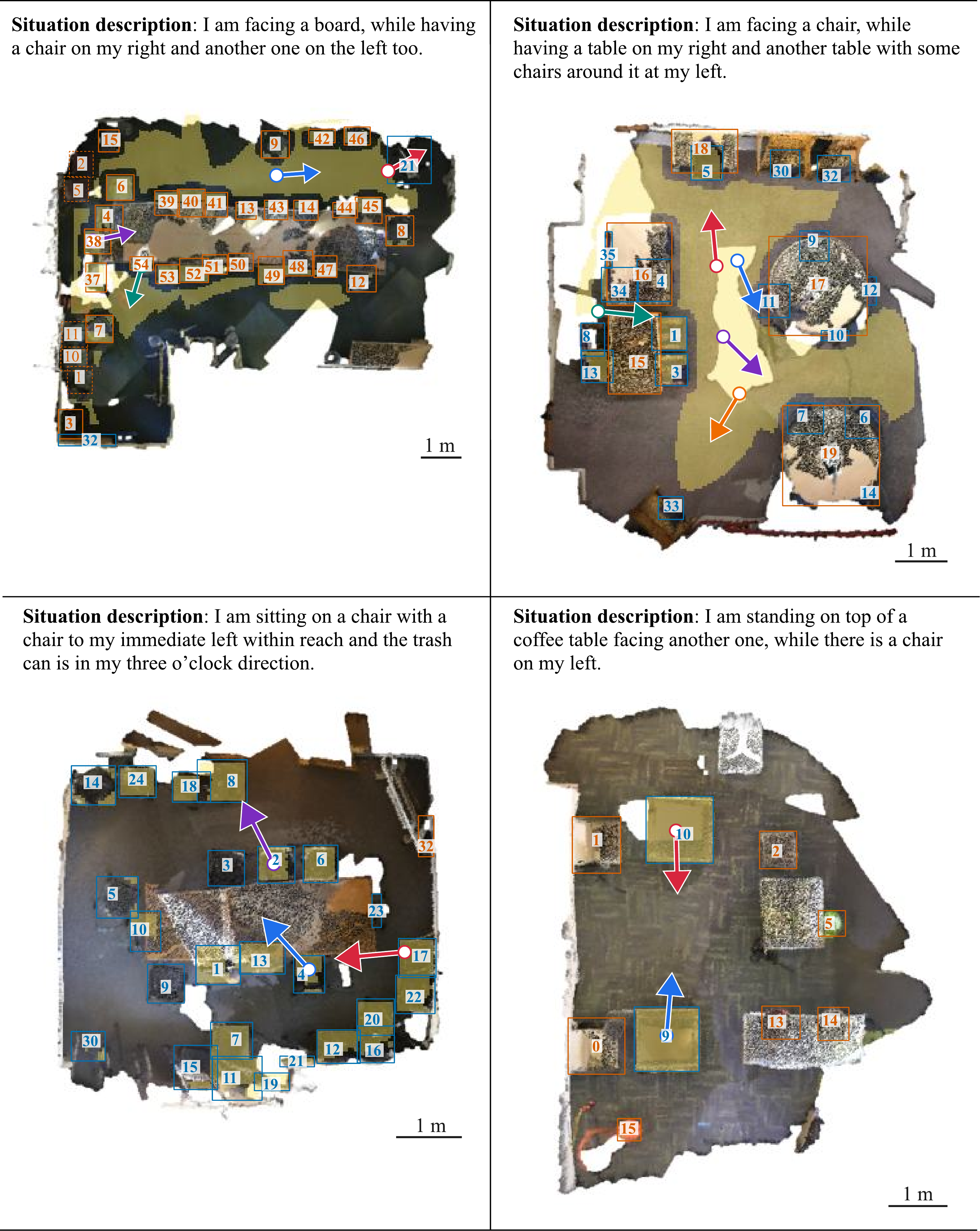}
\setcounter{figure}{6}%
\caption{One description, many poses. Each panel views a validation scene from above and carries
the situation description of the benchmark above it. The red
arrow is the pose the benchmark annotates and the blue, purple, green and orange arrows are
further poses that satisfy every clause of the same description. Each arrow begins at a circle
that marks the standpoint and points along the orientation, and the pale yellow
region is the whole admissible set. Boxes mark every instance of the classes the description
names, numbered so that an alternative resting on a different instance of the same class can
be checked. Each
panel is scaled to its own room and carries its own one-meter bar. The scans are drawn for
visualization only.}
\label{fig:zonegrid}
\end{figure*}

\section{Limitations}
\label{sec:limitations}

\paragraph{Representation.} Several commitments make the formulation tractable and bound what
it can represent. The scene is encoded as a bird's-eye-view grid. All geometry above a cell is
pooled into one feature vector and one mean height, so a scan containing two storeys or a
mezzanine is collapsed into a single layer, and no candidate can be placed above another. The
estimated pose inherits this flattening. We recover a position on the ground plane and a planar orientation.
A viewpoint has six degrees of freedom and this accounts for three of them. A description that
depends on elevation, or on the direction of gaze above the horizon, cannot be expressed.
A multi-level scene would add a floor factor,
$p(\mathrm{floor})\,p(x\mid\mathrm{floor})\,p(\psi\mid x,\mathrm{floor})$, to the same
factorization.

\paragraph{Reasoning.} Two further commitments concern the information the field uses rather
than the information it stores. A candidate is scored from the range, the direction and the
height of each cell relative to that candidate. None of these terms encodes what is visible
from the candidate. A person interprets ``I am facing a board'' in part by whether the board is
visible from the standpoint, and an occluding wall between the agent and a referent leaves our
score unchanged. The formulation also resolves every spatial term against the estimated
viewpoint. It recovers the position and orientation of the speaker and does not determine which
type of frame the description employs. A description may instead invoke the intrinsic front of
a referent, or a fixed direction such as north, and the model represents neither.

\paragraph{Supervision.} The band $b$ is fixed for every description, whereas the region over which
an annotated orientation remains valid varies from one description to another. An annotation
of admissible regions would let the band adapt. SQA3D annotates one pose per description, so
a retained alternative cannot be scored.

\paragraph{Scope.} Both benchmarks consist of static indoor scans of single rooms, and both are
built over the same corpus of reconstructions. The scene does not change, the agent does not
move through it, and space beyond the reconstruction is not represented.

\paragraph{The answering pathway.} The estimated situation is not consumed by an answering
model here. How a situation should be represented for an answering system, and how such a
system should be conditioned on one, are open questions of design rather than of measurement.
Our field yields a distribution over poses rather than a single pose, so an answering model
could be conditioned on that distribution instead of on a committed estimate, and the
architectures that would use such a signal are not yet established. We leave this direction to
future work.

\section{Qualitative Results}
\label{sec:qualitative}

Eighteen validation situations appear in a shared format. Figures~\ref{fig:qual-success-a}
and~\ref{fig:qual-success-b} show successful estimates, Figures~\ref{fig:qual-fail-a}
and~\ref{fig:qual-fail-b} show failures, and Figures~\ref{fig:qual-rec-a}
and~\ref{fig:qual-rec-b} show reranker recoveries. The caption of
Figure~\ref{fig:qual-success-a} defines the panels and markings used by all six.
Figures~\ref{fig:altposes-further-a} and~\ref{fig:altposes-further-b} then show the four highest-ranked poses for
twenty-four further validation situations in the panel format of Figure~5.

\clearpage
\begin{figure*}[p]
\centering
\includegraphics[width=0.96\textwidth]{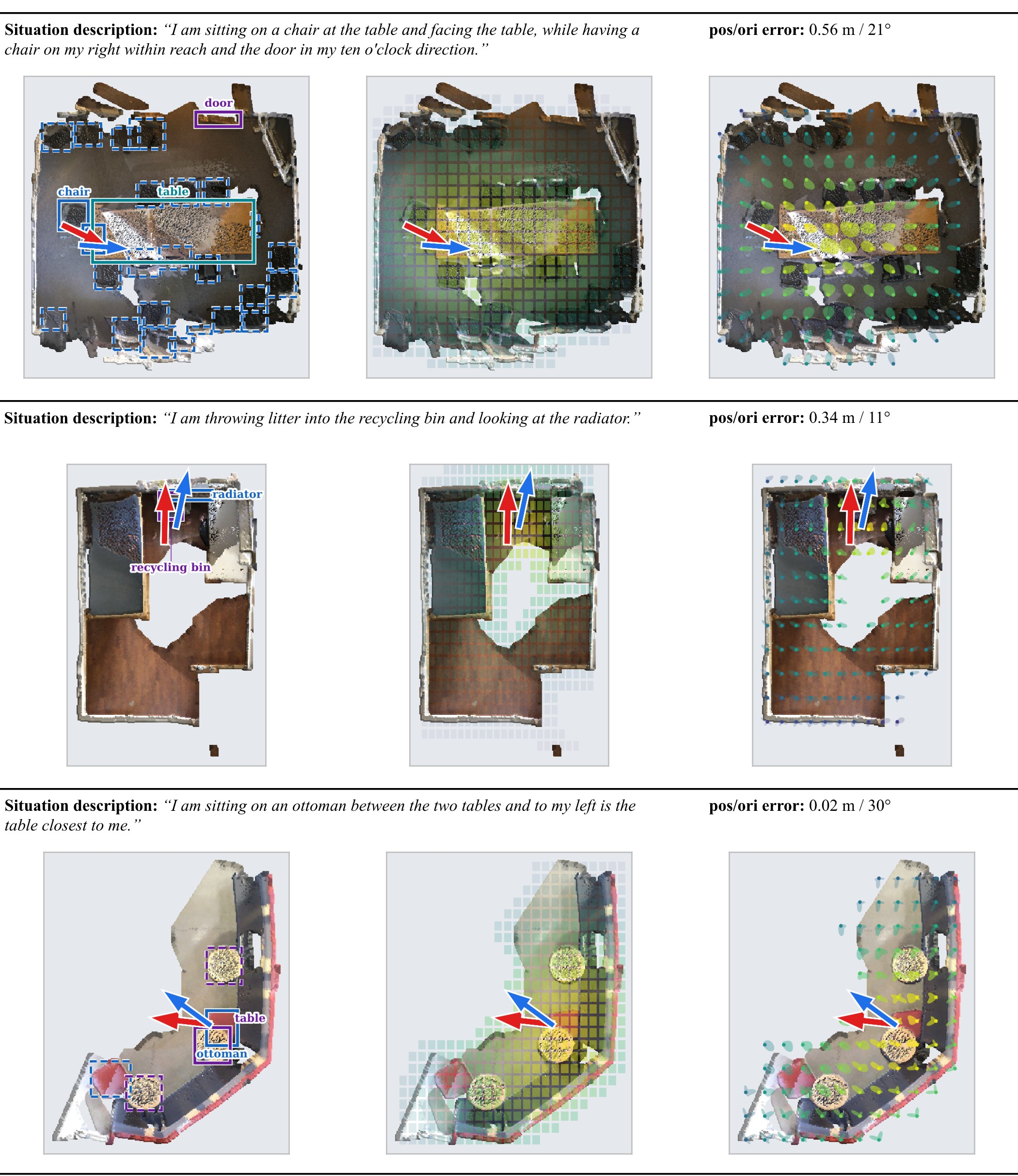}
\setcounter{figure}{7}%
\caption{Successful estimates from validation (I). Each row is one situation, with
the header quoting its description and giving the position and orientation errors
of the estimated pose. The left image shows the top-down scan with the annotated
pose in red and the estimated pose in
blue. Boxes mark the objects whose ScanNet label appears in the description. The objects nearest the annotated pose are solid, one for each mention of their label, and the others are dashed.
The
middle image overlays the position marginal on the decode lattice, with brighter
and more opaque cells carrying more mass. The right image draws the orientation
conditional as a rose diagram at every other supported cell, where each lobe
extends toward likelier orientations with its color and opacity set by the position
marginal at that cell, and the small dot marks the cell center.}
\label{fig:qual-success-a}
\end{figure*}

\begin{figure*}[p]
\centering
\includegraphics[width=0.96\textwidth]{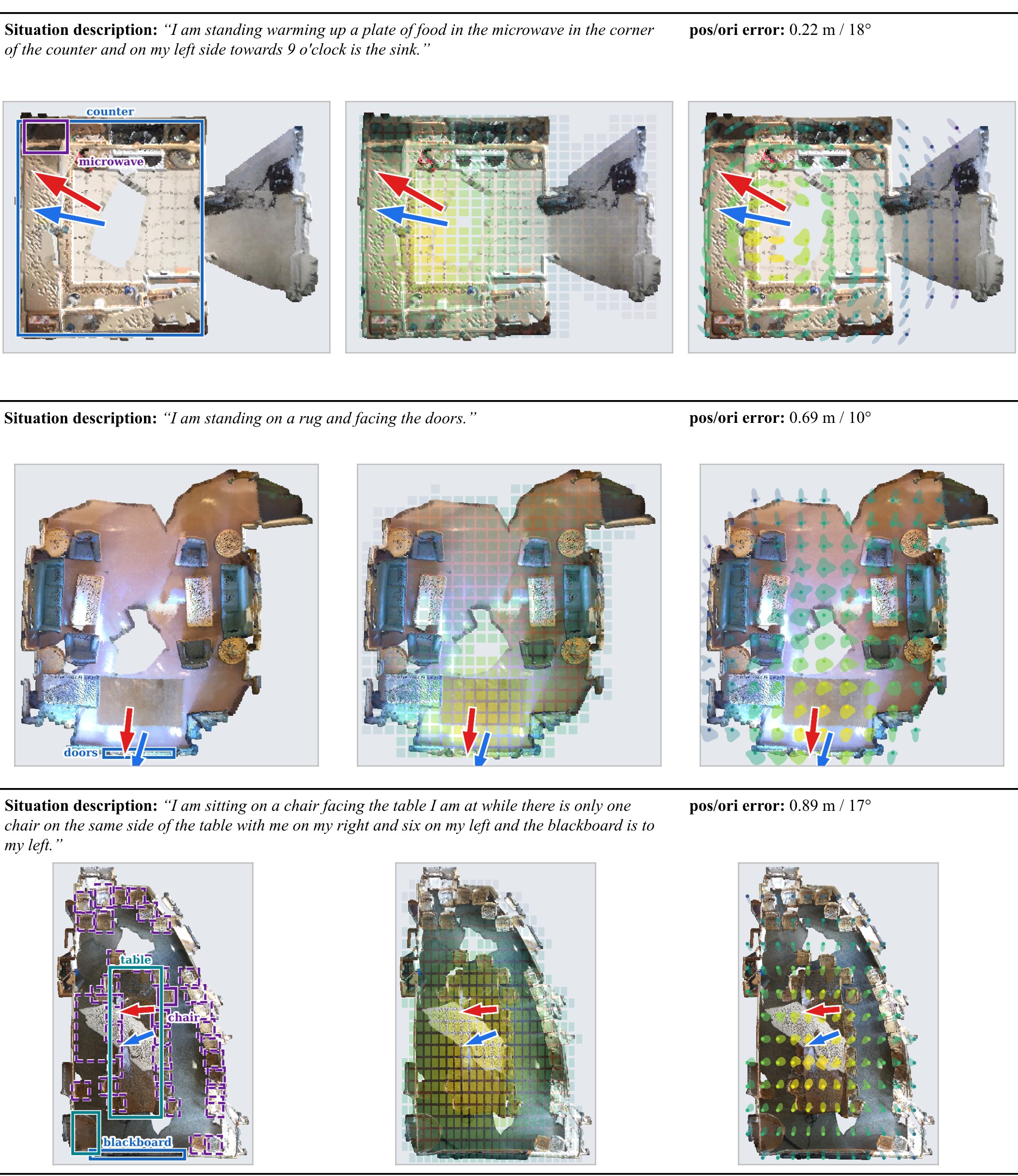}
\setcounter{figure}{8}%
\caption{Successful estimates from validation (II). Panels and markings follow
Figure~\ref{fig:qual-success-a}.}
\label{fig:qual-success-b}
\end{figure*}

\begin{figure*}[p]
\centering
\includegraphics[width=0.96\textwidth]{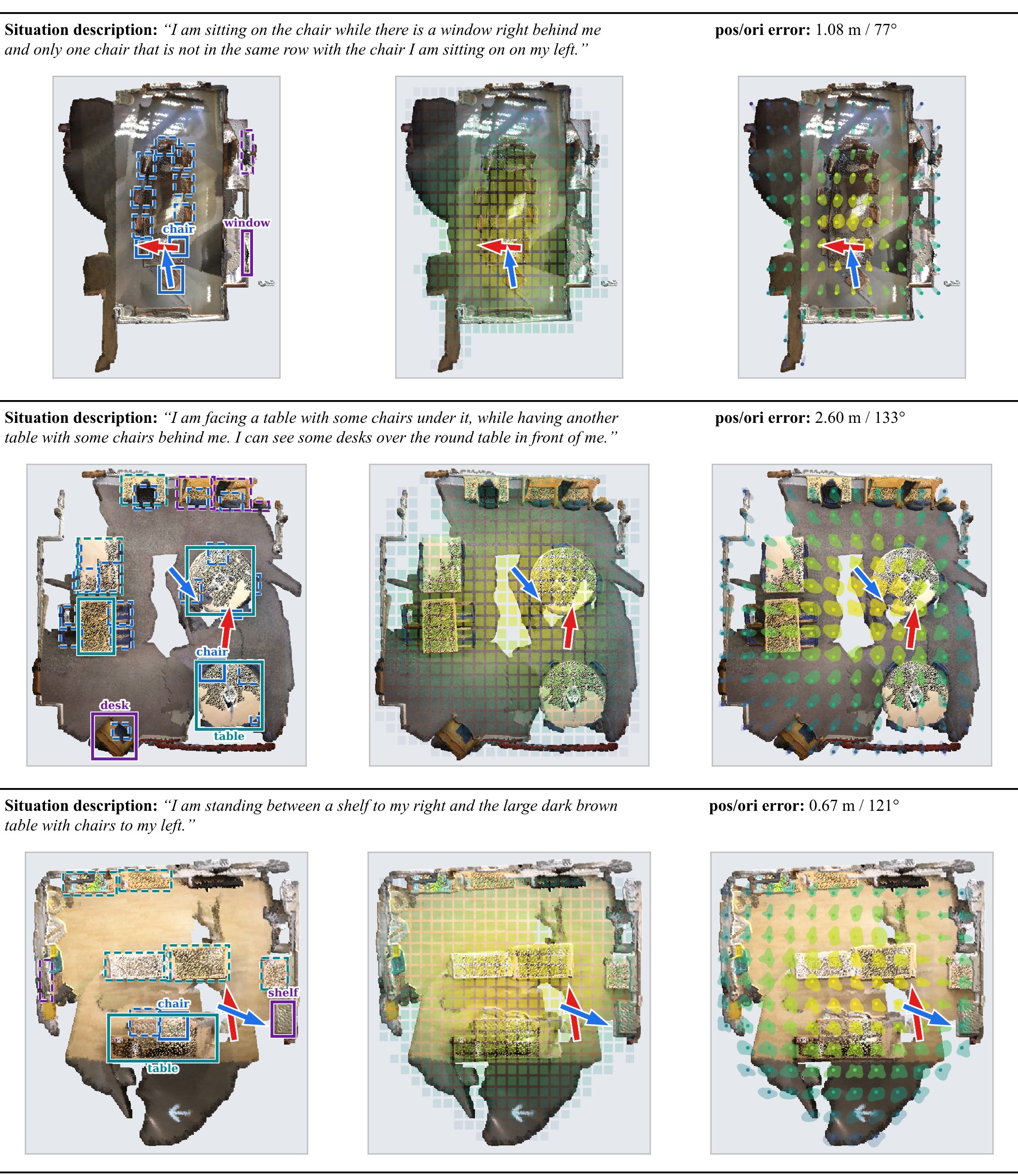}
\setcounter{figure}{9}%
\caption{Estimation failures from validation (I). Each row is one situation whose
estimated pose misses the loose thresholds. Panels and markings follow
Figure~\ref{fig:qual-success-a}.}
\label{fig:qual-fail-a}
\end{figure*}

\begin{figure*}[p]
\centering
\includegraphics[width=0.96\textwidth]{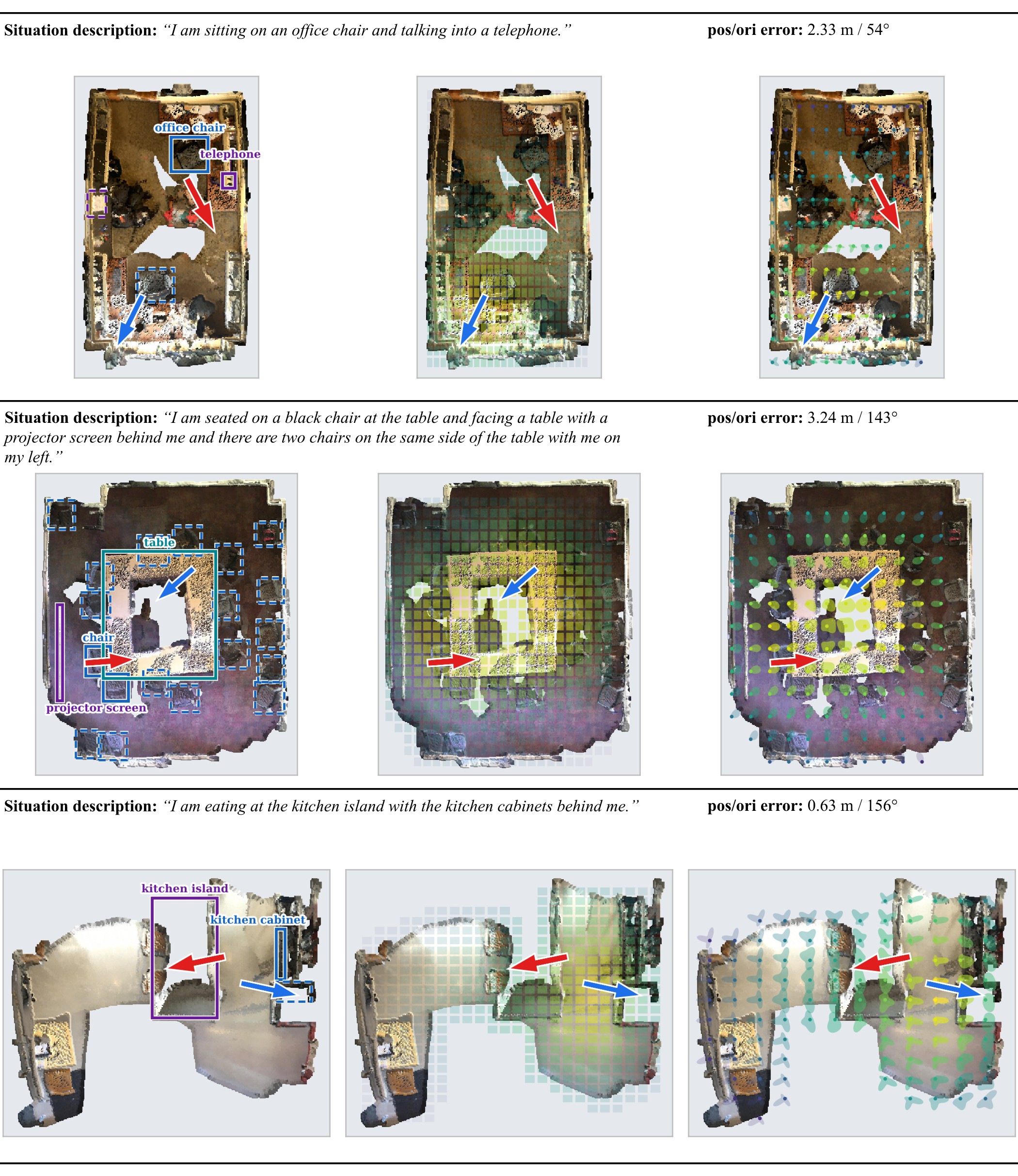}
\setcounter{figure}{10}%
\caption{Estimation failures from validation (II). Panels and markings follow
Figure~\ref{fig:qual-success-a}.}
\label{fig:qual-fail-b}
\end{figure*}

\begin{figure*}[p]
\centering
\includegraphics[width=0.96\textwidth]{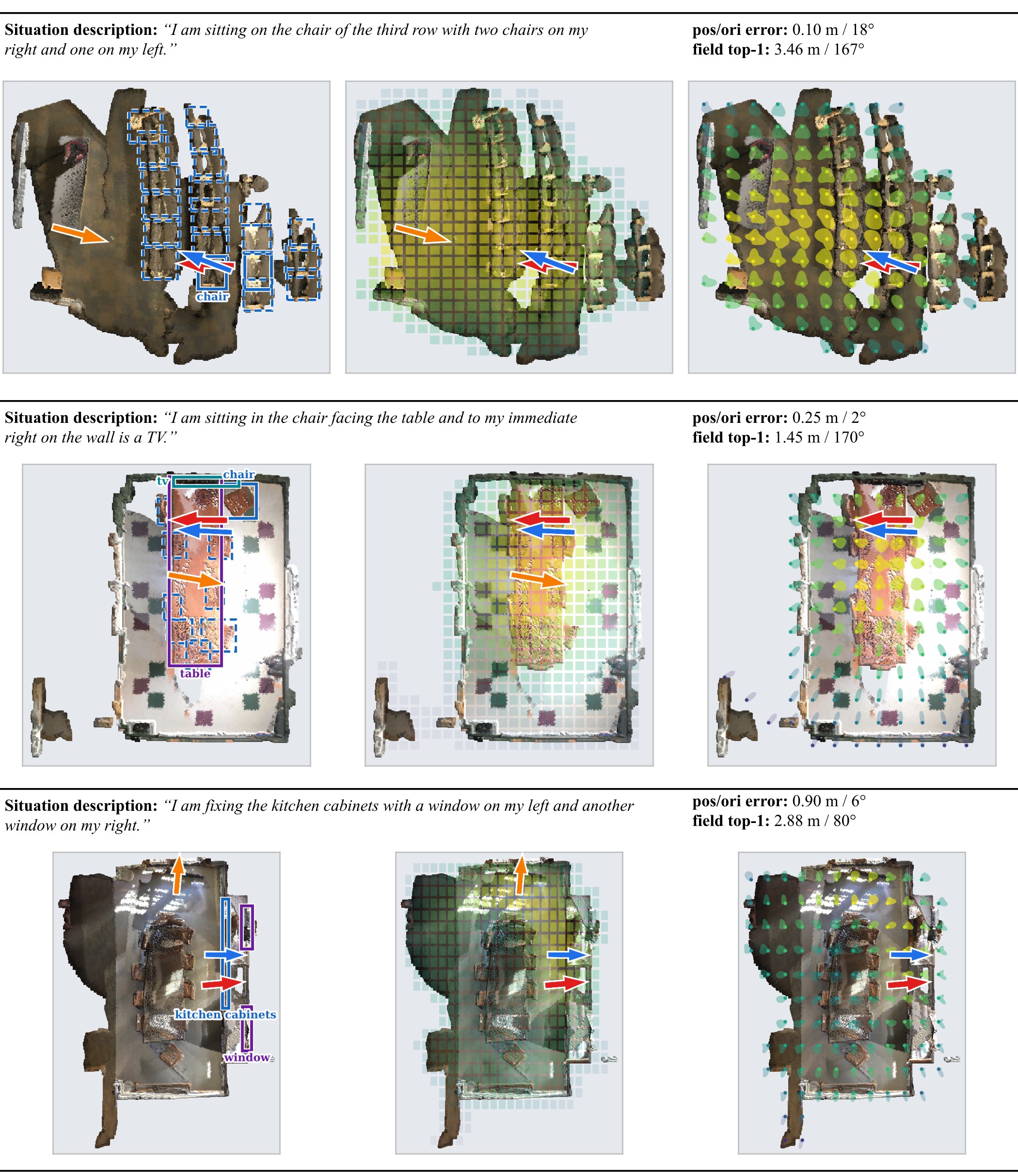}
\setcounter{figure}{11}%
\caption{Reranker recoveries from validation (I). Each row is one situation where the top-1
candidate of the compatibility field misses the loose thresholds and the
reranked estimate is correct. The orange arrow shows the field's top-1 candidate before reranking
and the header additionally gives its position and orientation
errors. Panels and markings otherwise follow Figure~\ref{fig:qual-success-a}.}
\label{fig:qual-rec-a}
\end{figure*}

\begin{figure*}[p]
\centering
\includegraphics[width=0.96\textwidth]{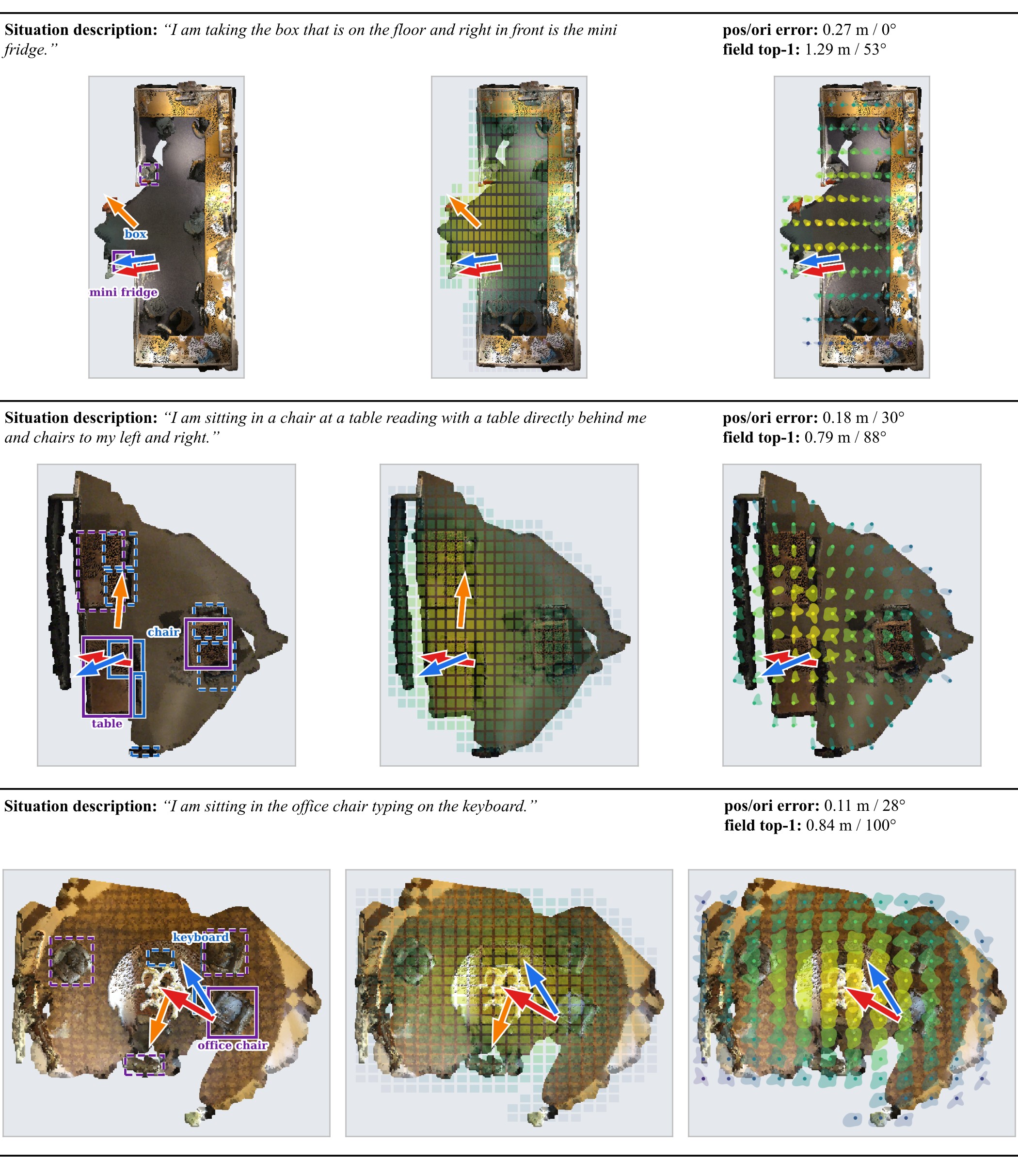}
\setcounter{figure}{12}%
\caption{Reranker recoveries from validation (II). Panels and markings follow
Figures~\ref{fig:qual-success-a} and~\ref{fig:qual-rec-a}.}
\label{fig:qual-rec-b}
\end{figure*}

\begin{figure*}[p]
\centering
\includegraphics[width=0.90\textwidth]{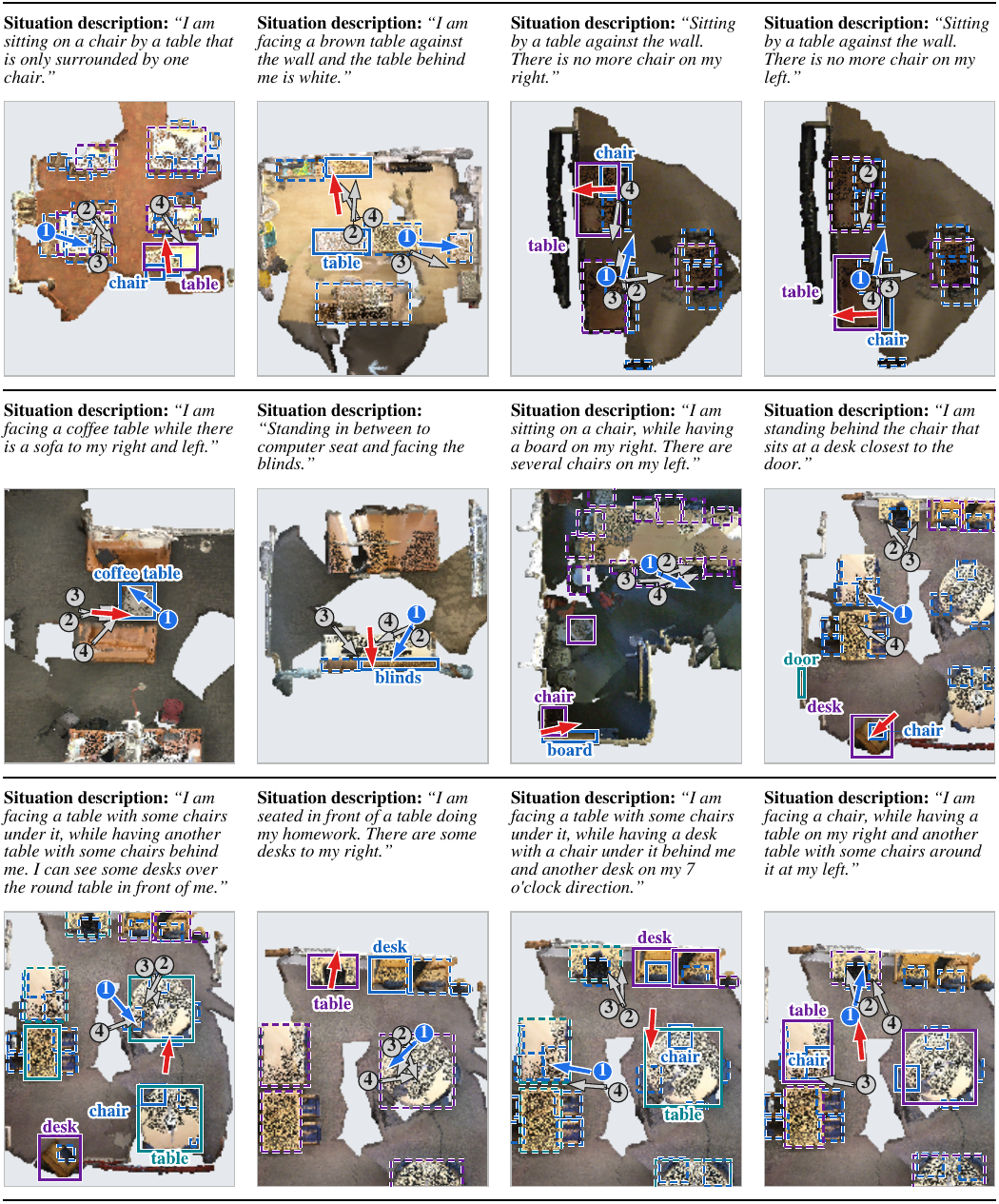}
\setcounter{figure}{13}%
\caption{Retained alternative poses on validation, further situations (I). Each panel shows one situation from
above with its description, in the format of Figure~5. The red arrow is the annotated pose, and
the numbered arrows are the four highest-ranked poses after reranking and refinement, where pose 1 is the
estimate of
VantagePoint. Boxes mark the objects whose ScanNet label appears in the description. The objects nearest the annotated pose are solid, one for each mention of their label, and the others are dashed.
In
every situation the estimate is scored as an error at the loose thresholds. Panels of the same scene are
adjacent, and the panels were selected by inspection.}
\label{fig:altposes-further-a}
\end{figure*}

\begin{figure*}[p]
\centering
\includegraphics[width=0.90\textwidth]{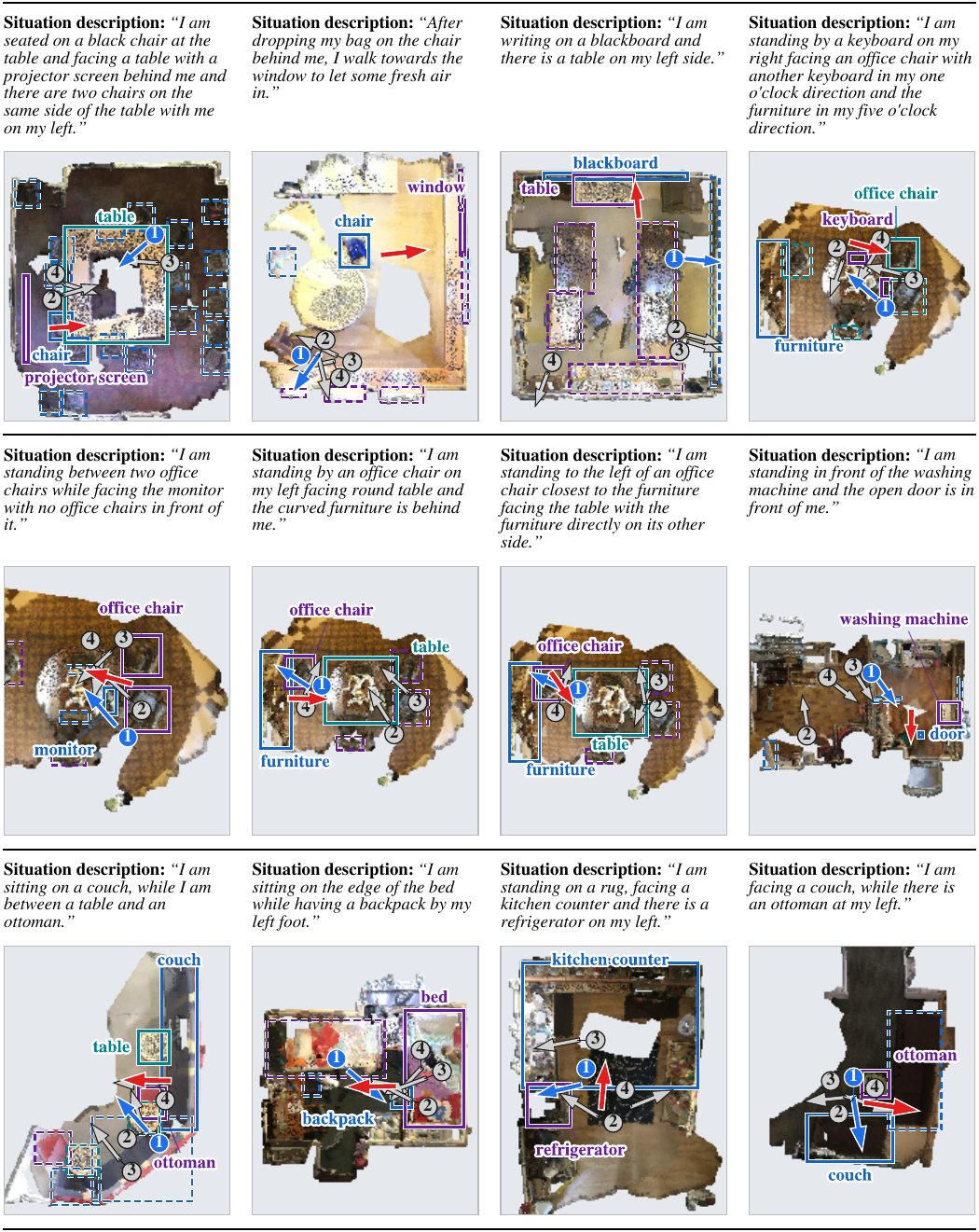}
\setcounter{figure}{14}%
\caption{Retained alternative poses on validation, further situations (II). Panels and markings follow
Figure~\ref{fig:altposes-further-a}.}
\label{fig:altposes-further-b}
\end{figure*}

\end{document}